\documentclass[11pt, a4paper, logo]{stockmark}

\usepackage[numbers]{natbib}
\usepackage{fontspec}
\usepackage{xeCJK}

\setCJKsansfont{HaranoAjiGothic-Regular.otf}[BoldFont = HaranoAjiGothic-Bold.otf]
\setCJKmonofont{HaranoAjiGothic-Regular.otf}[BoldFont = HaranoAjiGothic-Bold.otf]

\usepackage{float}    
\usepackage{makecell} 
\usepackage{tocloft}  
\usepackage{tabularx} 
\usepackage{needspace}
\usepackage[hang, flushmargin]{footmisc}
\usepackage{fancyvrb}
\usepackage{fvextra} 
\usepackage{framed}
\definecolor{shadecolor}{RGB}{248,248,248}
\usepackage{colortbl} 
\definecolor{groupgray}{RGB}{225,225,225}

\newenvironment{Shaded}
  {\begin{snugshade}}
  {\end{snugshade}}

\newenvironment{Highlighting}
  {\VerbatimEnvironment
   \begin{Verbatim}[commandchars=\\\{\},fontsize=\scriptsize,breaklines=true,breakanywhere=true]}
  {\end{Verbatim}}

\newenvironment{JSONHighlighting}
  {\xeCJKsetup{CJKecglue={}}
   \VerbatimEnvironment
   \begin{Verbatim}[commandchars=\\\{\},fontsize=\scriptsize,breaklines=true,breakanywhere=true,breaknonspaceingroup=true]}
  {\end{Verbatim}}
\newcommand{\KeyTok}[1]{\textcolor[rgb]{0.56,0.13,0.00}{#1}}
\newcommand{\DecValTok}[1]{\textcolor[rgb]{0.25,0.63,0.44}{#1}}

\newcommand{\StringTok}[1]{\textcolor[rgb]{0.25,0.44,0.63}{#1}}

\hypersetup{
    colorlinks=true,
    linkcolor=blue,
    citecolor=blue,
    filecolor=blue,
    urlcolor=blue,
    pdfpagemode=UseNone,
    pdfstartview=FitH
}

\renewcommand{\today}{}

\title{\centering Stockmark-OCR: Failure-Driven Render-as-Annotation Synthesis with Verifiable Preference and Policy Optimization for Complex Japanese Documents}
\author[*]{
\small
Shi Chen, Hayato Aida, Makoto Morinaga, Kosuke Arima
\vspace{0.2cm}
\\
\small
\textbf{Stockmark Inc.}
\vspace{0.5cm}
  \\
  {\tiny
  \raggedright{
  \tiny
  \hspace{25.2em}
  \includegraphics[height=1.0em]{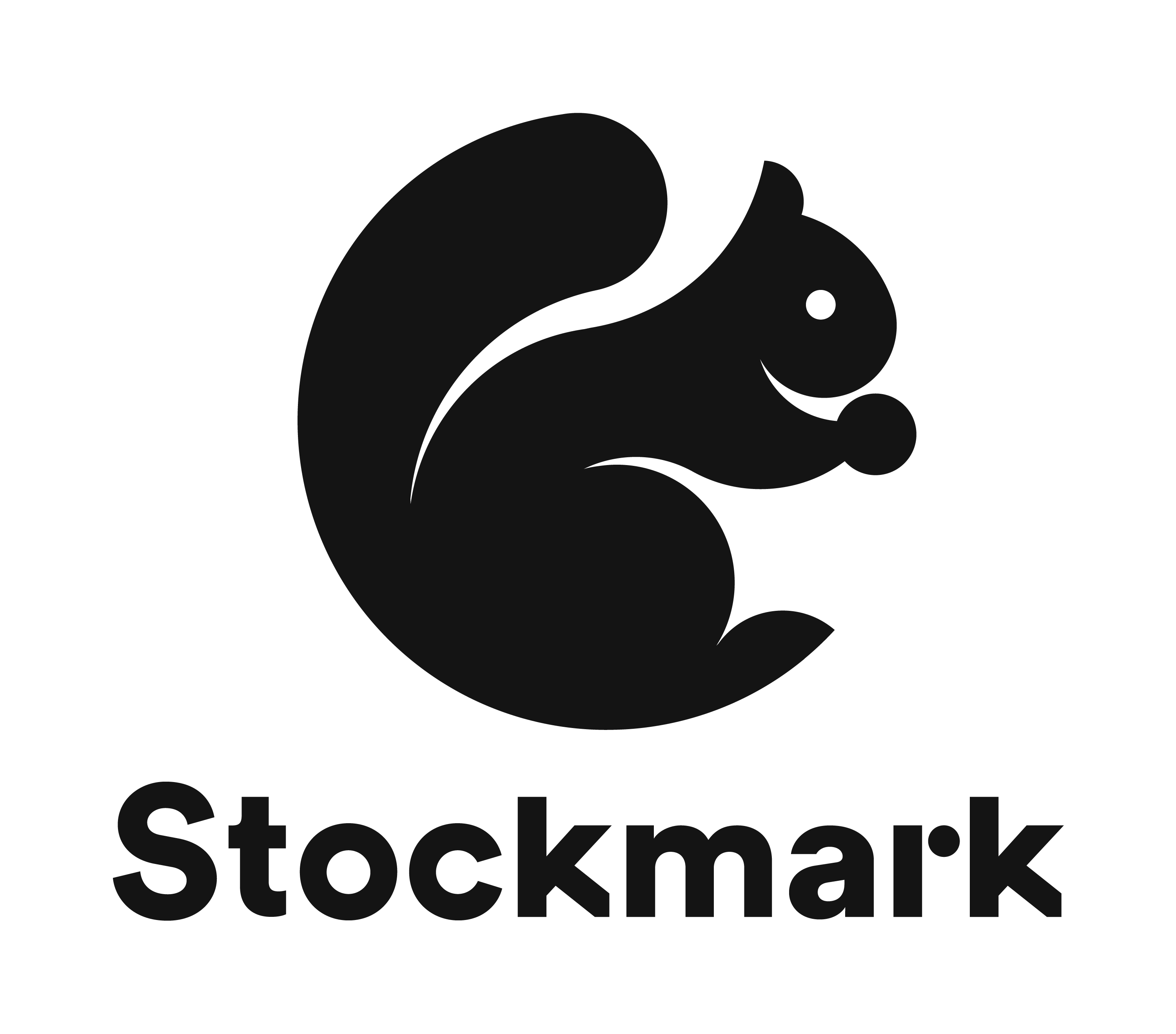} \textbf{Official Website}: \href{https://stockmark.co.jp/}{https://stockmark.co.jp/}  \\
  \tiny
  \hspace{-5.2em}
  \includegraphics[height=1.0em]{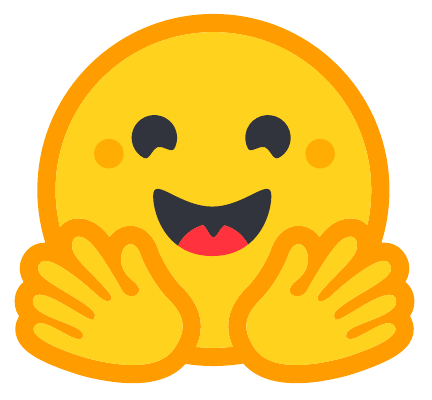} \textbf{Model}: \href{https://huggingface.co/stockmark/Stockmark-OCR}{stockmark/Stockmark-OCR} \\
  }

  }
}

\begin{abstract}

\vspace{-0.5cm} 

We present Stockmark-OCR, a 0.8B-parameter end-to-end structured OCR model for complex Japanese documents. Mixed vertical and horizontal writing, non-local reading orders induced by multi-column layouts (段組) and two-page spreads (見開き), a very large mixed character set, and handwriting make Japanese documents a weak spot of existing document parsing models. We address this with two methods. The first is \textbf{failure-driven render-as-annotation synthesis}: a data engine describes pages as code and renders them, so that block classes, bounding boxes, reading order, and text are all taken directly from the rendering process. This natively covers vertical typesetting, tate-chū-yoko, warichū, furigana, two-page spreads, and synthetic handwriting; what to synthesize is decided by the model's failure patterns, and a difficulty grading supports curriculum learning on about 600K synthetic pages. The second is \textbf{verifiable preference and policy optimization}: using the text layer of born-digital PDFs as a verifiable reference, which removes the need for human transcription of real pages, we first perform Verifiable Preference Optimization with DPO on on-policy preference data, correcting the model's greedy decoding path with its own good samples, and then Verifiable Policy Optimization with DAPO, optimizing online a composite verifiable reward that explicitly encodes typical failures of Japanese documents such as missed text, text swallowed into figures, local repetition, and spread-order errors. Stockmark-OCR achieves an Overall score of 93.58 and a text edit distance of 0.0579 on OmniDocBench-JASyn, both the best among all compared models. It obtains the lowest CER (0.0628) on the real vertical-document benchmark VJRODa, and a 1$-$CER of 0.8849 on JaWildText handwriting OCR, the highest among end-to-end document parsing models with up to 3B parameters.

\end{abstract}

\begin{document}

\maketitle

\newpage
\setlength{\cftbeforesecskip}{6pt}
\setlength{\cftbeforesubsecskip}{4pt}
\setcounter{tocdepth}{2}
\tableofcontents

\newpage
\makeatletter
\g@addto@macro\appendix{%
  \counterwithin{table}{section}\renewcommand{\thetable}{\thesection\arabic{table}}%
  \counterwithin{figure}{section}\renewcommand{\thefigure}{\thesection.\arabic{figure}}}
\makeatother
\section{Introduction}\label{sec:1}

Document parsing converts scanned pages, photographs, or PDF pages into a machine-readable representation that preserves the layout structure, and it is the entry point of retrieval-augmented generation (RAG), document question answering, and knowledge-base construction. In recent years, end-to-end vision-language models (VLMs) have progressively replaced multi-module pipelines composed of text detection, text recognition, and layout analysis: general-purpose VLMs can directly output Markdown or HTML, while specialized document parsing models such as MinerU2.5-Pro, PaddleOCR-VL-1.6, and Xiaomi-OCR-0 match or even exceed much larger models on public benchmarks such as OmniDocBench with only about 1B parameters.

These advances, however, have been built mainly on Chinese and English documents. Japanese documents pose a distinct set of challenges, and existing models perform markedly worse on Japanese than on Chinese and English.

\subsection{Characteristics and Challenges of Japanese Document OCR}\label{sec:1.1}

\textbf{Vertical and mixed writing.} Newspapers, books, and municipal newsletters (広報) and neighborhood circulars (回覧板) are largely set in vertical writing (縦書き): characters run top to bottom and columns run right to left. Vertical body text frequently coexists with horizontal tables and captions on the same page, and digits or abbreviations inside vertical text are set horizontally within a single character cell (縦中横, tate-chū-yoko). A model must first determine the writing direction of each region and then the reading order; an error at either step scrambles an entire passage.

\textbf{Complex reading order.} Vertical multi-column layouts (段組), two-page spreads (見開き, read right page first, then left page), and cross-column headlines and sections in newspapers require the model to infer non-local reading paths on a two-dimensional layout. Such reading orders are rare in horizontally written Chinese and English documents.

\textbf{A large mixed character set.} Japanese simultaneously uses kanji, hiragana, katakana, Latin letters, and full-width and half-width symbols. The Jōyō kanji list alone contains 2,136 characters, the JIS level-1 and level-2 sets contain 6,355 kanji, and personal and place names involve even more variant forms. Visually similar characters (e.g., 「未 / 末」, 「ソ / ン」, 「ー / 一」) and full-/half-width variants are common sources of confusion in OCR.

\textbf{No word delimiters, and phonetic annotations.} Japanese is not segmented by spaces, and line breaks can occur between almost any two characters, so the model must correctly join text across lines while preserving paragraph and list boundaries. Furigana (ルビ) are small phonetic glosses printed beside the main text and should be ignored in transcription; warichū (割注) are inline notes set in two lines of small type and must be written into the main text according to a fixed convention.

\textbf{Dense administrative and business layouts.} Neighborhood circulars, application forms, schedules, and menus consist of grids, forms, and short fields, so block granularity and class boundaries (e.g., table vs. body text, title vs. body text) are inherently ambiguous.

\textbf{Handwriting and capture conditions.} Handwritten notes, whiteboards, and photographed documents introduce glyph variation, perspective distortion, and lighting changes at the same time.

As a result, document parsing models that perform well on Chinese and English degrade markedly when transferred to Japanese, especially on real documents dominated by vertical writing (Chapter~\ref{sec:4}).

To address these challenges, this work targets both data and post-training. On the data side, we propose \textbf{failure-driven render-as-annotation synthesis}, which generates complex Japanese layouts precisely and controllably: because the ground truth (GT) comes directly from the rendering process, phenomena that are hard to annotate manually, such as vertical writing, two-page spreads, and warichū, are annotated exactly, and the direction of synthesis is determined by the model's failure patterns (Chapter~\ref{sec:2}). On the post-training side, we propose \textbf{verifiable preference and policy optimization}, which extends training from synthetic pages to real documents that lack human-annotated ground truth: the text layer of born-digital PDFs and the rendered GT provide automatically verifiable references, which in turn support Verifiable Preference Optimization with DPO~\cite{dpo} on on-policy preference data and Verifiable Policy Optimization with DAPO~\cite{dapo} (Chapter~\ref{sec:3}).

\subsection{Related Work}\label{sec:1.2}

\paragraph{General-purpose vision-language models}

Large general-purpose VLMs can perform document parsing through prompting. The models of this kind compared in this work are Qwen3.8-27B and Qwen3.8-Flash-Next~\cite{qwen38}, gemma-4-31B-it~\cite{gemma}, and Nemotron-3-Nano-Omni-30B-A3B-Reasoning~\cite{nemo}. They have broad knowledge, but their inference cost is high: with thinking enabled, the output for a single page can reach tens of thousands of tokens. Their output format also depends on the prompt, so structural stability is lower than that of specialized models.

\paragraph{Specialized document parsing models}

MistralOCR-4.1~\cite{mistral} is a commercial document OCR service offered through an API that returns structured results with bounding boxes and block classes. DeepSeek-OCR-2~\cite{dsocr2} is an end-to-end document OCR model from DeepSeek-AI. Its encoder, DeepEncoder V2, is a language-model-style visual encoder that reorders visual tokens semantically with learnable causal flow queries, and its decoder is a 3B MoE (about 0.57B active parameters) that generates the Markdown of a whole page in one pass. GLM-OCR~\cite{glm} is a 0.9B document OCR model released by Zhipu AI, consisting of a CogViT visual encoder and a GLM-0.5B language decoder, trained with a multi-token prediction (MTP) loss and full-task reinforcement learning; its official SDK first detects the layout with PP-DocLayoutV3 and then recognizes regions in parallel. MinerU2.5-Pro~\cite{mineru} keeps its 1.2B architecture unchanged and uses a data engine to expand the training data from under 10 million to 65.5 million samples, measuring sample difficulty by cross-model consistency, iteratively correcting annotations of hard cases, and finally aligning with GRPO; at inference it performs layout detection followed by block-wise recognition. PaddleOCR-VL-1.6~\cite{paddle} is a two-stage system at the 0.9B scale (PP-DocLayoutV3 layout detection plus VL recognition) that improves weak regions through region-aware data augmentation and progressive post-training (data filtering and reinforcement learning). Xiaomi-OCR-0~\cite{xiaomi} is based on Qwen3.5-0.8B; it builds about 170 million OCR samples and undergoes text anchoring, continued pretraining, and mixed-task reinforcement learning, covering both document parsing and OCR question answering. TeleOCR~\cite{teleocr} is a 1.4B model with the Qwen2.5-VL architecture; its official pipeline first has the model analyze the page layout and then recognizes each detected region with a region-type-specific prompt. Infinity-Parser2~\cite{infinity2} builds Infinity-Doc2-5M, about 5 million bilingual (Chinese and English) samples, with a controllable rendering framework, and then performs joint reinforcement learning with verifiable rewards over eight document and multimodal tasks; it parses a whole page with a single prompt into a JSON list of layout elements (bbox, category, and text) in reading order, and is released as Flash (2B, Qwen3.5 dense architecture) for low latency and Pro (35B-A3B, Qwen3.5 MoE architecture) for accuracy. The training data of these open models are dominated by Chinese and English and hardly cover vertical Japanese.

\paragraph{Japanese document OCR models}

YomiToku~\cite{yomi} is a multi-module pipeline designed specifically for Japanese, consisting of four in-house models for text detection, text recognition (over 7,000 characters, vertical writing, and handwriting), layout analysis, and table structure recognition, plus reading-order estimation. It is strong at recognizing vertical text but does not output formulas. sarashina2.2-ocr~\cite{sara} is an end-to-end Japanese-English OCR model from SB Intuitions (a SigLIP2 visual encoder with Sarashina2.2-3B-Instruct) that outputs Markdown in reading order, with tables in HTML, formulas in LaTeX, and figures marked by bounding boxes. Stockmark-Nemotron-3-Nano-Omni-JapanDocReader~\cite{jdr} is our previous work, which injects structured document parsing into a 30B-A3B reasoning multimodal model while controlling forgetting through mixed training with question-answering data, followed by reinforcement learning with parsing-specific rewards; it retains general document understanding but has a high per-page inference cost.

\subsection{Contributions}\label{sec:1.3}

\begin{itemize}

\item \textbf{Failure-driven render-as-annotation synthesis.} We organize document synthesis as a data engine. Pages are generated in a render-as-annotation manner: classes, bounding boxes, reading order, and text are all taken from the rendering result, so the GT matches the image character by character and natively covers Japanese-specific typesetting (vertical typesetting, tate-chū-yoko, warichū, furigana, two-page spreads, synthetic handwriting, and capture degradation). What to synthesize is determined not by evaluation benchmarks but by the model's failure patterns: the training side summarizes failures into describable features, the data side designs generators accordingly, and the data are accepted based on within-group reward differences in reinforcement learning, forming a closed loop of diagnosis, generation, acceptance, and training. Complementarily, a real-data stream turns the text layer of born-digital PDFs into \textbf{verifiable references that replace human transcription}.
  
\item \textbf{Difficulty control of synthetic data and curriculum learning.} We assign each synthetic page an interpretable difficulty: page features are extracted along three axes (layout, content, and visual), the percentile of each feature in a frozen reference corpus serves as its score, and the average is split into easy, medium, and hard by the tertiles of the reference corpus. Visual degradation is graded by strength and constrained by a legibility threshold, so that difficulty reflects genuine recognition difficulty rather than illegible images. On this basis, supervised fine-tuning follows an easy-to-hard curriculum: the share of hard pages increases and the share of easy pages decreases phase by phase, with per-phase quotas obtained by iterative proportional fitting under the constraint that each sample is used exactly once. This lets the capacity-limited 0.8B model first master the output format and common layouts before gradually learning dense vertical text, long tables, and formula-heavy pages, and prevents degenerate behaviors such as loops and truncation from forming early in training on samples that cannot yet be fitted.
  
\item \textbf{Verifiable preference and policy optimization.} After curriculum SFT, the two post-training stages share a set of automatically verifiable references: the text layer for real pages, the rendered GT for synthetic pages, and additional structural references for block-annotated pages. In the Verifiable Preference Optimization stage, we use DPO on on-policy preference data, building preference pairs from the model's own samples with bbox-aware character alignment so that the model's good samples correct its greedy decoding path. In the Verifiable Policy Optimization stage, we use DAPO to optimize online a composite verifiable reward that explicitly encodes typical failures of Japanese documents such as missed text, text swallowed into figures, local repetition, and spread-order errors, and we concentrate compute on pages with a learning signal through variance-based page selection. The whole process requires no human transcription of real pages.
  
\item \textbf{A compact model for complex Japanese documents.} Stockmark-OCR has only 0.8B parameters, outputs block-level JSON with classes, bounding boxes, and reading order in one pass from a fixed three-token instruction, covers vertical writing and two-page spreads, tables, formulas, and handwriting, and can be deployed directly with vLLM.

\end{itemize}

\section{Data Engine}\label{sec:2}

The training data of Stockmark-OCR are produced by a data engine that follows two principles. The first is \textbf{render-as-annotation}: the GT of a synthetic page comes from the rendering process itself rather than from post-hoc annotation. The second is \textbf{failure-driven}: the direction of synthesis and page selection is determined by the model's failure patterns rather than by evaluation benchmarks. As shown in Figure 1, the engine comprises two complementary data streams. The \textbf{synthetic stream} generates pages programmatically, with the class, bounding box, reading order, and text of every block given directly by the rendering process; it is used for supervised fine-tuning and as scored synthetic pages in post-training. The \textbf{real stream} extracts real pages from born-digital PDFs collected from the web and uses the PDF text layer as a verifiable reference without human transcription; it is used for reward computation in preference optimization and reinforcement learning, and a subset of its pages additionally carries block-level annotations. The outputs of both streams are decontaminated against the evaluation sets (Section~\ref{sec:2.4}), and their iteration is driven by the model's failure patterns (Section~\ref{sec:2.3}).

\begin{figure}[H]
\centering
\includegraphics[width=0.95\linewidth]{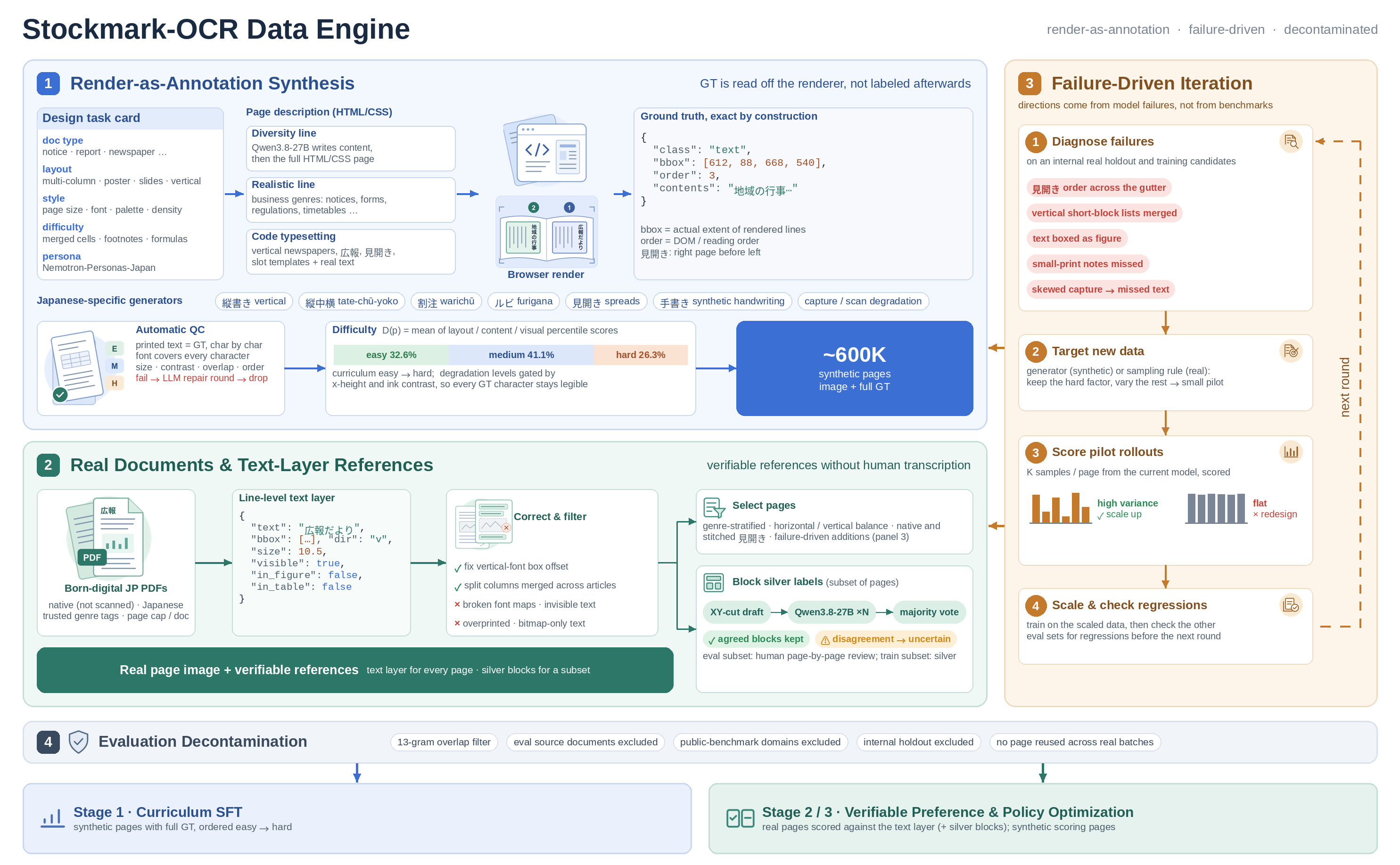}
\caption{Overview of the data engine: (1) render-as-annotation synthesis (Section~\ref{sec:2.1}); (2) real documents and text-layer references (Section~\ref{sec:2.2}); (3) failure-driven data iteration (Section~\ref{sec:2.3}); (4) evaluation decontamination (Section~\ref{sec:2.4}).}
\end{figure}

\subsection{Render-as-Annotation Synthesis}\label{sec:2.1}

\textbf{Two generation pipelines.} Synthetic pages are produced by two generation pipelines, both of which describe pages in HTML/CSS and render them with a browser engine:

\begin{itemize}

\item The \textbf{diversity pipeline} aims to cover as many combinations of document types, layouts, visual styles, and difficulty features as possible, so that the model acquires layout understanding that does not depend on specific templates and generalizes better to unseen layouts. To this end, it first samples a design task card for each page, combining a document type, a layout archetype (single column, multiple columns, newspaper, sidebar, card grid, poster, slide, vertical multi-column layout, etc.), page size, font style, color scheme, text density, several difficulty features (e.g., merged cells, multi-level headers, footnotes, inline formulas, and borderless tables), and a writer persona. The LLM (Qwen3.8-27B~\cite{qwen38}; ``the LLM'' in the rest of this section refers to this model) first writes structured content from the task card and then generates the full-page HTML/CSS; pages that fail automatic checks after rendering are returned to the LLM for repair together with a list of issues. Layouts that require precise control are not delegated to the LLM but typeset by code, including the article layouts of vertical newspapers and municipal newsletters, two-page spreads, and skeleton templates in which the LLM draws only a layout with slots and code fills the slots with real text.
  
\item The \textbf{realism pipeline} aims to approximate the genre distribution and detailed characteristics of real business documents, narrowing the distribution gap between synthetic pages and the real documents of deployment scenarios. It generates pages by business-document genre, such as notices, application forms, regulations, white papers, earnings summaries (決算短信), and timetables: it first fixes the issuing organization, the recipient, and the subject, then a genre-specific generator produces the page specification, and a set of rewriting operations introduces phenomena common in real documents, such as lists, tables with row spans, empty cells, short lines, page furniture, and furigana.

\end{itemize}

\textbf{Writer personas.} Content written by a single LLM under the same prompt tends to be homogeneous in topic, wording, and style. To increase textual diversity, the writer persona on the task card is sampled from Nemotron-Personas-Japan~\cite{personas}, a dataset of synthetic personas grounded in the demographic distribution of Japan, with attributes such as age, occupation, region of residence, and interests. The LLM writes the page content from the identity, standpoint, and tone of the sampled persona, which yields richer variation in subject matter, vocabulary, and style within the same document type.

\textbf{Content and assets.} The body text comes from copyright-free literary works, current statutes, court decisions with personal names removed, article passages extracted from collected documents with personal information replaced, public timetable data, and public English corpora; the remaining text is written by the LLM from the task card, and all organization names are synthetic. Fonts cover Mincho, Gothic, UD, rounded, textbook, brush, and handwriting styles, and are selected on the condition that they cover every character on the page, avoiding font fallback during rendering that would make the GT inconsistent with the image. Photographs and illustrations are retrieved from a stock library by semantic search and then selected by the LLM; statistical charts, transit maps, floor plans, and organization charts are drawn programmatically, with labels drawn from the same source as the body text.

\textbf{Japanese-specific generators.} Vertical typesetting relies directly on the browser's vertical layout capability, and tate-chū-yoko, warichū (notes set in two lines at half size), and furigana (generated automatically by morphological analysis; readings are not part of the GT) can all be generated in a controlled way. Vertical newspapers and municipal newsletters use code-typeset grids of article boxes that deliberately break the regular grid, introducing articles spanning columns, nested articles, and wrapped images. Two-page spreads are composed by placing two single pages side by side and adding curvature and shading at the gutter, with the GT ordered right page first, then left page. Statutes and court decisions keep their real article and paragraph numbering structure. Handwritten pages do not rely on real handwriting; starting from handwriting fonts, procedural perturbations are applied at the line level (slant, baseline wobble) and the character level (rotation, displacement, scaling, pen pressure, ink density, and glyph-outline deformation), so that the same character is written differently each time it appears. Handwritten formulas are first typeset in LaTeX and then replaced with handwritten glyphs. Capture and scan degradations (paper curvature, perspective, background, lighting, finger occlusion, and skewed scanning) apply the same geometric transformation to the GT bounding boxes, and blocks cut off by the frame are not allowed. Among these generators, two-page spreads, the irregular layouts of vertical newspapers, and capture and skew degradations were added during failure-driven iteration to address specific failures (Section~\ref{sec:2.3}).

\textbf{Quality control.} The core principle of the synthetic stream is render-as-annotation: the bounding box of a text block is computed from the actual positions of the rendered lines in the block and encloses only the text itself, and the printed text is compared with the GT content character by character to ensure that they match. After rendering, each page is automatically checked for font size, contrast, block overlap, whitespace ratio, out-of-bounds and overflowing content, and consistency between reading order and geometric position; failing pages enter a repair round and are discarded if they still fail. After generation, all outputs are scanned with rules to remove problematic pages, such as copied example tables, overused templates, leftover source code outside formulas, and language mixing, as well as pages whose figure boxes contain paragraph text. Finally, GT overlays are inspected page by page on a stratified sample.

\textbf{Difficulty grading and visual degradation.} The difficulty of each page is determined by the position of its page features within a frozen reference corpus. Features fall into three axes: layout (number of blocks, side-by-side blocks, ratio of reading-order inversions, vertical writing, heading depth, crowdedness, and class entropy), content (number of characters, table cells and merges, borderless tables, formula length, rare kanji, and text inside figures), and visual (degradation level, small text, low contrast, and background). For feature \(f_k\), the score is its percentile in the reference corpus \(\mathcal{R}\):
\[ s_k(p) = \frac{\left|\{\, r \in \mathcal{R} : f_k(r) < f_k(p) \,\}\right|}{|\mathcal{R}| - 1}, \qquad D(p) = \frac{1}{3}\left( A_{\mathrm{layout}}(p) + A_{\mathrm{content}}(p) + A_{\mathrm{visual}}(p) \right), \]
where the axis score \(A_a\) is the mean of the feature scores on that axis, and pages are split into easy, medium, and hard by the tertiles of \(D\) on the reference corpus. Visual degradation is divided into several levels by strength, from pristine digital, light compression, print-and-scan, binarization, and photocopy to phone capture, fax, show-through, and ink bleed. All degradations are subject to a legibility threshold: the x-height and ink contrast of the text are measured on the clean rendering, and if small text or contrast falls below a threshold after degradation, the degradation is resampled or its level reduced, ensuring that every character in the GT remains legible in the image.

\subsection{Real Documents and Text-Layer References}\label{sec:2.2}

\textbf{Collection and text layer.} Real pages are taken from Japanese PDFs collected from the web. We first distinguish born-digital documents from scans by their PDF structure, keep only born-digital Japanese documents with reliable genre labels, and limit the number of pages sampled per document. For each page, a PDF parser extracts line-level text spans with their text, position, writing direction, and font size, and records whether each span lies inside a figure, inside a table, and whether it is visible on the page (excluding white text, occluded text, and hidden text that is not rendered). Line boxes of vertical fonts are systematically offset, which we correct uniformly; text from adjacent columns of vertical newspapers can be merged into a single column, which we split by distance and gaps in the content stream. Pages with broken font mappings, excessive invisible text, overprinted text, or text stored as bitmaps are filtered out.

\textbf{Page selection.} Real pages are sampled with stratification by genre, balancing horizontal and vertical writing and controlling the share of plain single-column text pages. Vertical two-page spreads include both born-digital landscape spreads and spreads composed from two adjacent pages of the same vertical document. To focus post-training on pages where the model tends to fail, we additionally add pages with mixed text and figures and pages dense in short text outside figures, according to failure patterns, and apply skewed-scan degradation to part of them (Section~\ref{sec:2.3}).

\textbf{Block-level annotation.} The text layer contains only line-level text, without block boundaries, classes, or reading order. To reward block segmentation and classes in reinforcement learning, we annotated block-level GT on a subset of real pages. First, draft groups are produced on the corrected text layer with XY-cut~\cite{xycut}. XY-cut is a recursive layout segmentation algorithm: it projects the text spans of a region onto the horizontal and vertical axes, splits the region in two along the widest whitespace gap in the projections, and recurses on the sub-regions until no sufficiently wide gap remains; the resulting leaf regions are candidate blocks, and the order of the recursive cuts gives an initial reading order. The draft groups are then refined at paragraph cues, after which Qwen3.8-27B samples each page several times to merge fragments, assign classes, and add blocks that do not exist in the text layer (e.g., figures). Blocks that coincide across samples are kept by majority vote, and blocks without agreement are marked as uncertain.

\subsection{Failure-Driven Data Iteration}\label{sec:2.3}

The iteration of both the synthetic and the real stream is determined by the model's failure patterns rather than by evaluation benchmarks. Each round of iteration consists of four steps. First, the training side analyzes the current model's outputs on an internal real held-out set and training candidates, and summarizes failures into describable features that can be reproduced in data, such as out-of-order reading across the gutter of vertical spreads, merging of vertical lists of short items, text boxed as figures due to unclear figure-text boundaries, missed small-print notes, and text missed under skewed capture. Second, the data side designs a synthetic generator or a real-page sampling rule for each feature, keeping the difficulty factors that cause the failure while varying the others, and first delivers a small pilot set. Third, the training side samples and scores the pilot pages several times with the current model, and uses the magnitude of within-group reward differences to judge whether the batch can provide a learning signal for post-training; the data are scaled up only if they pass. Finally, after training on the scaled-up data, other evaluation sets are checked for regressions before the next round begins. Table 1 summarizes how the main failure patterns are addressed in the two streams.

\begin{table}[H]
\centering
\caption{Failure patterns and how they are addressed in the two data streams. ``---'' means that the failure is handled only by the other stream or by post-training (Chapter~\ref{sec:3}).}
\fontsize{7}{8.5}\selectfont
\renewcommand{\arraystretch}{1.15}
\begin{tabularx}{\textwidth}{@{}>{\raggedright\arraybackslash}p{2.5cm}>{\raggedright\arraybackslash}X>{\raggedright\arraybackslash}X@{}}
\toprule
\textbf{Failure pattern} & \textbf{Synthetic stream (Section~\ref{sec:2.1})} & \textbf{Real stream (Section~\ref{sec:2.2})} \\
\midrule
Out-of-order reading across the gutter of vertical spreads & Two single pages side by side with gutter curvature and shading; GT right page first, then left page & Born-digital landscape spreads, and spreads composed from adjacent pages of the same vertical document \\
Vertical lists of short items merged & --- & Block-annotated pages that reward block segmentation in reinforcement learning \\
Text boxed as a figure & Labels inside figures drawn from the same source as the body text; pages with paragraph text inside figure boxes removed & Additional pages with mixed text and figures and pages dense in short text outside figures \\
Small-print notes missed & Small text as a difficulty feature; legibility threshold keeps small text legible after degradation & --- \\
Text missed under skewed capture & Paper curvature, perspective, skewed scanning, etc., with GT boxes transformed accordingly & Skewed-scan degradation applied to part of the real pages \\
\bottomrule
\end{tabularx}
\end{table}

The two streams play different roles in the iteration. The synthetic stream can precisely control difficulty factors and provides complete GT, making it suitable for filling layouts and phenomena missing in the SFT stage. The real stream lacks complete GT, but its page distribution matches deployment, and with text-layer references it can be scored in preference optimization and reinforcement learning. In practice, the same failure pattern produces within-group reward differences more readily on real pages than on synthetic pages, so later iterations focused on real pages, while synthetic pages were used mainly for SFT and as scored pages with complete GT in post-training.

\subsection{Evaluation Decontamination}\label{sec:2.4}

All synthetic and real pages are checked against the evaluation sets for 13-gram text overlap, and pages whose overlap exceeds a threshold are removed. In addition, source documents of evaluation sets are excluded entirely, source domains of public evaluation sets are excluded at the domain level, and documents of the internal held-out set are excluded as well; real pages are not resampled across batches, and the real corpora used by the synthetic stream also exclude documents and domains from evaluation sources.

\section{Training Strategy}\label{sec:3}

Stockmark-OCR is initialized from Qwen3.5-0.8B-Base~\cite{qwen35} and trained in three stages (Figure 2). Stage 1 performs supervised fine-tuning on synthetic data following a difficulty curriculum and establishes the output format and basic recognition ability. Stages 2 and 3 together constitute \textbf{verifiable preference and policy optimization}: both use the model's own samples as training samples (on-policy) and score them with automatically verifiable references (the born-digital PDF text layer for real pages, the rendered GT for synthetic pages, and additional structural references for block-annotated pages), extending supervision from synthetic pages to real pages that lack human-annotated ground truth. Specifically, Stage 2 performs Verifiable Preference Optimization with DPO~\cite{dpo} on on-policy preference data, optimizing the policy on offline-constructed preference pairs, and Stage 3 performs Verifiable Policy Optimization with DAPO~\cite{dapo}, optimizing it online with a composite verifiable reward. Training hyperparameters of each stage are given in Appendix~\ref{sec:D}.

\begin{figure}[H]
\centering
\includegraphics[width=0.95\linewidth]{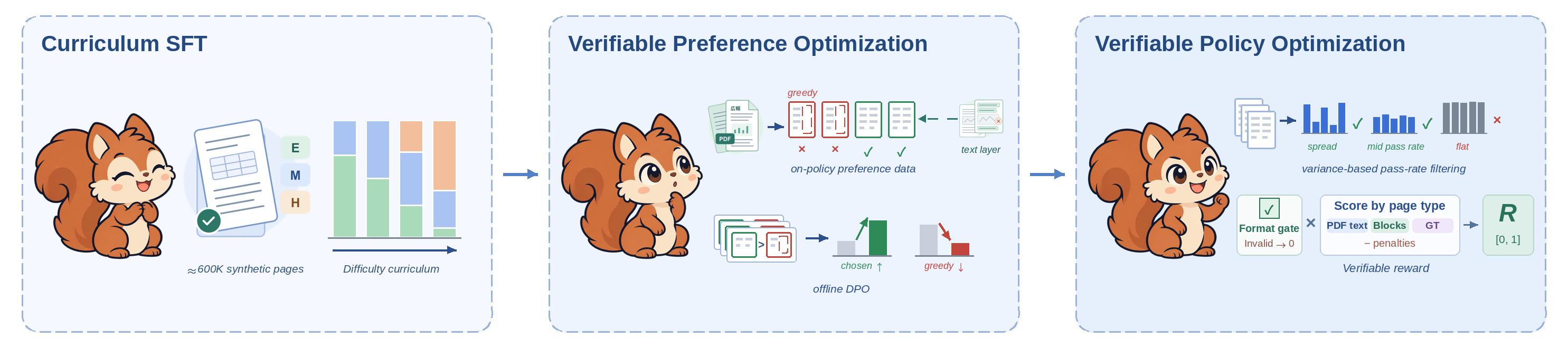}
\caption{Three-stage training pipeline.}
\end{figure}

All three training stages and inference share one image-resizing rule, Qwen's smart\_resize: the image height and width are rounded to multiples of 32 while preserving the aspect ratio (the vision encoder uses 16-pixel patches and merges each 2$\times$2 group of adjacent patches, so every 32$\times$32 region corresponds to one visual token), and the total pixel count is constrained to 2.5--3.6 MP, with images above the upper bound scaled down and images below the lower bound scaled up proportionally. Each page is therefore represented by roughly 2,400--3,500 visual tokens, enough to resolve glyph details in dense vertical text and small annotations. During training each image is resized only once under this rule, so the resulting visual-token grid matches the one vLLM produces from the original image at inference; the offline sampling in Stage 2 and the online rollouts in Stage 3 are performed at the same resolution, which avoids a distribution shift in the input grid between training and inference. At deployment, the client resizes images with the same rule beforehand, which makes the resizing on the vLLM side an identity operation (Appendix~\ref{sec:A}).

\subsection{Output Schema}\label{sec:3.1}

Given a page image \(I\) and a fixed instruction \(q\), the policy \(\pi_\theta\) autoregressively generates a JSON sequence \(y\) representing an array of blocks \((e_1, \dots, e_n)\) in reading order. Each block \(e_k = (c_k, \mathbf{b}_k, s_k)\) consists of a class \(c_k\), a bounding box \(\mathbf{b}_k\), and transcribed content \(s_k\), corresponding to the JSON fields \texttt{class}, \texttt{bbox}, and \texttt{contents}; the field \texttt{order} records the position of the block in reading order (starting from 1, consistent with the array order). The bounding box \(\mathbf{b}_k = (x_0, y_0, x_1, y_1)\) is given in integer coordinates normalized to 0--1000 by page width and height; the bounding box of a text block encloses only the text itself (Section~\ref{sec:2.1}). There are 9 classes; their definitions and the format of \texttt{contents} are listed in Table 2, and complete examples are given in Appendix~\ref{sec:C}.

\begin{table}[H]
\centering
\caption{Output classes and the format of their \texttt{contents}.}
\fontsize{7}{8.5}\selectfont
\renewcommand{\arraystretch}{1.15}
\begin{tabularx}{\textwidth}{@{}>{\raggedright\arraybackslash}p{2.5cm}>{\raggedright\arraybackslash}X>{\raggedright\arraybackslash}X@{}}
\toprule
\textbf{Class} & \textbf{Meaning} & \textbf{\texttt{contents}} \\
\midrule
\texttt{text} & Body paragraphs and list items & plain text \\
\texttt{title} & Document titles and section headings of all levels & plain text \\
\texttt{caption} & Titles and descriptions of figures and tables & plain text \\
\texttt{page\_header} & Page header & plain text \\
\texttt{page\_footer} & Page footer & plain text \\
\texttt{page\_number} & Page number & plain text \\
\texttt{table} & Tables, including grid-like menus, schedules, and forms & HTML \\
\texttt{formula} & Display formulas & LaTeX \\
\texttt{figure} & Graphic regions such as photographs, illustrations, statistical charts, maps, organization charts, and flowcharts & empty string (text inside figures is not transcribed) \\
\bottomrule
\end{tabularx}
\end{table}

The current version does not transcribe text inside figures: a figure block provides only its class and bounding box, with an empty string as \texttt{contents}. Axis labels, legends, and annotations inside photographs, illustrations, and statistical charts are not output, while captions outside the figure are transcribed normally as \texttt{caption} blocks. This convention keeps scattered labels inside figures out of the reading order of the main text; where information inside a figure is needed, downstream applications can crop the original image by the bounding box and process it separately. Correspondingly, the text-layer reference excludes text inside figures (Section~\ref{sec:3.3.1}), while main text wrongly boxed as a figure (swallowed text) is penalized in the reward (``figure dominance'' and ``figure over text'' in Table 4); node regions of organization charts and flowcharts are exempted from ``figure over text'' so that outputs following this convention are not penalized.

\subsection{Stage 1: Curriculum SFT}\label{sec:3.2}

On the synthetic dataset \(\mathcal{D}_{\mathrm{syn}} = \{(I, q, y^\ast)\}\), the training objective is next-token cross-entropy with the multi-token prediction (MTP) auxiliary loss of Qwen3.5:
\[ \mathcal{L}_{\mathrm{SFT}}(\theta) = -\,\mathbb{E}_{(I,q,y^\ast)\sim\mathcal{D}_{\mathrm{syn}}} \sum_{t=1}^{|y^\ast|} \log \pi_\theta\!\left(y^\ast_t \mid I, q, y^\ast_{<t}\right) \;+\; \lambda_{\mathrm{MTP}}\, \mathcal{L}_{\mathrm{MTP}} . \]

The vast majority of samples use the fixed short instruction \texttt{STMK OCR}, and a small number use a medium-length written specification. This design internalizes the output specification in the model weights instead of repeating a long specification in every request (Appendix~\ref{sec:B}).

\textbf{SFT data.} The synthetic data used for supervised fine-tuning comprise about 600K pages, mostly Japanese with some English, covering horizontal and vertical writing, business documents and publications of many genres, tables and formulas, handwriting, and degradations ranging from pristine digital to photographed and photocopied pages; every page carries the difficulty level described in Section~\ref{sec:2.1}.

\textbf{Difficulty curriculum.} A 0.8B model has limited capacity. If hard pages (dense vertical text, long tables, and formula-heavy pages) are mixed in uniformly from the start, early gradients are largely spent on samples that cannot yet be fitted, which easily induces degenerate behaviors such as loops and truncation. Following curriculum learning~\cite{curriculum}, we therefore let the model first master the output format and common layouts and then gradually increase the share of hard samples. The data engine assigns each page a difficulty level \(d(x) \in \{\mathrm{E}, \mathrm{M}, \mathrm{H}\}\) (Section~\ref{sec:2.1}). We divide training progress \(\tau = t / T\) into phases \(\Phi_1, \dots, \Phi_K\), sample within phase \(k\) according to target proportions \(\mathbf{p}_k = (p_k^{\mathrm{E}}, p_k^{\mathrm{M}}, p_k^{\mathrm{H}})\), and require
\[ p_1^{\mathrm{H}} \le p_2^{\mathrm{H}} \le \cdots \le p_K^{\mathrm{H}}, \qquad p_1^{\mathrm{E}} \ge p_2^{\mathrm{E}} \ge \cdots \ge p_K^{\mathrm{E}} , \]
i.e., the share of easy samples decreases and the share of hard samples increases phase by phase, and the first two phases contain no hard samples. We use a four-phase curriculum; the actual proportions of each phase are given in Table 3. Since the total number of samples \(N_d\) in each difficulty bucket is fixed and each sample is used exactly once, we use iterative proportional fitting (IPF) to solve for the actual quotas \(n_{k,d}\), so that the row proportions approximate \(\mathbf{p}_k\) and the column sums satisfy \(\sum_k n_{k,d} = N_d\). Samples within a phase are drawn without replacement and shuffled, and the whole epoch is read in this order.

\begin{table}[H]
\centering
\caption{Proportions (\%) of easy / medium / hard samples in each phase of the difficulty curriculum, i.e., the actual composition of each phase of the SFT data after IPF fitting to the bucket sizes (ungraded handwritten pages are counted as medium).}
\fontsize{8}{10}\selectfont
\renewcommand{\arraystretch}{1.15}
\resizebox{\textwidth}{!}{%
\begin{tabular}{lcccc}
\toprule
\textbf{Phase} & \textbf{Training progress \(\tau\)} & \textbf{easy} & \textbf{medium} & \textbf{hard} \\
\midrule
\(\Phi_1\) & 0--0.1 & 70.1 & 29.9 & 0.0 \\
\(\Phi_2\) & 0.1--0.4 & 50.1 & 49.9 & 0.0 \\
\(\Phi_3\) & 0.4--0.7 & 27.3 & 45.3 & 27.4 \\
\(\Phi_4\) & 0.7--1.0 & 8.0 & 31.8 & 60.2 \\
Overall & 0--1.0 & 32.6 & 41.1 & 26.3 \\
\bottomrule
\end{tabular}
}
\end{table}

\subsection{Stage 2: Verifiable Preference Optimization}\label{sec:3.3}

The Stage 1 model exhibits three typical failures on real pages: \textit{missed text} (an entire paragraph or column is not output), \textit{loops} (the same string is repeated until the length limit), and \textit{swallowed text} (a text region is boxed as a figure and not transcribed). Since real pages lack human annotation, these failures cannot be corrected by further SFT. We observe that, on real pages where the greedy output fails, the model's own samples often contain a correct and complete reading; this indicates that the model already has the required ability and that greedy decoding merely chose the wrong path. Based on this observation, we correct the model's bad samples with its own good ones. Concretely, this stage performs Verifiable Preference Optimization with DPO~\cite{dpo} on on-policy preference data~\cite{tajwar}: with the text layer and the rendered GT as verifiable references, preference pairs are built from the model's own samples (Sections~\ref{sec:3.3.1}--\ref{sec:3.3.2}) and optimized with the DPO objective (Section~\ref{sec:3.3.3}). Preference pairs are sampled once from the Stage 1 model and then optimized with standard offline DPO, without resampling during training.

\subsubsection{Text-Layer References and Element Matching}\label{sec:3.3.1}

For a born-digital PDF page \(x\), the reference consists of the line-level text-layer spans that are not inside figures, visible on the page, and actually inked:
\[ \mathcal{R}(x) = \{\, r \in \mathcal{S}(x) \;:\; \lnot\,\mathrm{in\_figure}(r) \,\wedge\, \mathrm{visible}(r) \,\wedge\, \mathrm{ink}(r) \,\}, \]

On this basis, duplicates caused by furigana and overprinting are removed, and the spans are sorted by reading direction and concatenated into the reference character sequence \(z^{\mathrm{ref}}\). Since the text layer contains no block boundaries, classes, or reading order, this reference only evaluates whether the text is read completely and correctly; structural supervision is provided by synthetic pages and block-level annotations (Section~\ref{sec:3.4.2}).

Predictions are paragraph-level blocks whereas the reference consists of line-level spans, so the two cannot be matched element by element. We therefore perform \textbf{bbox-aware alignment} at the character level: the content of each non-figure predicted block is cut into fixed-length fragments, which are first searched for among reference spans in a neighborhood obtained by expanding the block's bounding box, and then over the whole page if not found; exact matches take precedence and longer fragments allow fuzzy matching; matched reference positions are masked and cannot be claimed again. Let \(m_j \in \{0,1\}\) indicate whether the \(j\)-th reference character is matched, \(\hat m\) the number of matched predicted characters, and \(N_{\mathrm{neu}}\) the number of predicted characters falling on spans that are inside figures, invisible, or removed by cleaning (counted neither as correct nor as wrong). Character recall and precision are defined as
\[ R(y) = \frac{1}{|z^{\mathrm{ref}}|} \sum_{j} m_j, \qquad P(y) = \frac{\hat m}{|z^{\mathrm{pred}}| - N_{\mathrm{neu}}} . \]

A maximal run of consecutive unmatched reference characters whose length is at least \(\ell_{\mathrm{gap}}\) is counted as a \textbf{long gap}, and the number of long gaps is denoted \(n_{\mathrm{gap}}(y)\).

\subsubsection{Preference Pair Construction}\label{sec:3.3.2}

For each page \(x\), the Stage 1 policy generates a candidate set \(\mathcal{Y}(x) = \{y^{\mathrm{g}}\} \cup \{y^{(i)}\}_{i=1}^{K}\), where \(y^{\mathrm{g}}\) is the greedy output; additional samples are drawn on pages where the greedy output fails. The set of valid and clean candidates is defined as
\begin{multline*} \mathcal{Y}^{+}(x) = \{\, y \in \mathcal{Y}(x) : \mathrm{Valid}(y) \wedge n_{\mathrm{gap}}(y) = 0 \wedge R(y) \ge r_{\min} \\ \wedge P(y) \ge p_{\min} \wedge \lnot\,\mathrm{FigDom}(y) \wedge n_{\mathrm{cap}}(y) = 0 \,\}, \end{multline*}
where \(\mathrm{Valid}\) requires valid JSON, normal termination, and no loops, \(\mathrm{FigDom}\) indicates that the model's own figure boxes cover most of the reference text, and \(n_{\mathrm{cap}}\) is the number of fabricated figure or table numbers. \textbf{Targeted pairs} are constructed on pages where the greedy output fails:
\[ y^{+} = \operatorname*{arg\,max}_{y \in \mathcal{Y}^{+}(x)} \big( -n_{\mathrm{gap}}(y),\; -n_{\mathrm{cap}}(y),\; R(y) \big), \qquad y^{-} = y^{\mathrm{g}} \]
where the comparison is lexicographic. Because the negative is the greedy output, this construction acts directly on the decoding path used at deployment. In addition, all real-page preference pairs must satisfy direction and structure constraints: the recall and precision of the positive must not be markedly lower than those of the negative; the difference between the two must be large enough so that sampling noise is not mistaken for a preference; and the positive must have at least as many blocks as the greedy output:
\begin{gather*} R(y^+) \ge R(y^-) - \epsilon_R, \quad P(y^+) \ge P(y^-) - \epsilon_P, \\ \max\!\big(|\Delta R|, |\Delta P|\big) \ge \Delta_{\min}, \quad n_{\mathrm{blk}}(y^+) \ge n_{\mathrm{blk}}(y^{\mathrm{g}}) . \end{gather*}

For synthetic pages, the composite score \(r_{\mathrm{syn}}\) of Section~\ref{sec:3.4.2} is computed against the GT, and the score difference between the positive and the negative must exceed a given margin; when the quality of the positive is too low, the GT is used instead.

\subsubsection{Objective}\label{sec:3.3.3}

In addition to the DPO loss~\cite{dpo}, we add the length-normalized negative log-likelihood of the positive as an anchor term to suppress drift of the output format:
\[ \mathcal{L}_{\mathrm{S2}}(\theta) = -\,\mathbb{E}_{(x, y^+, y^-)} \left[ \log \sigma\!\left( \beta \log \frac{\pi_\theta(y^+ \mid x)}{\pi_{\mathrm{ref}}(y^+ \mid x)} - \beta \log \frac{\pi_\theta(y^- \mid x)}{\pi_{\mathrm{ref}}(y^- \mid x)} \right) \right] \;-\; \lambda\, \mathbb{E}\left[ \frac{1}{|y^+|} \log \pi_\theta(y^+ \mid x) \right], \]
where the reference policy \(\pi_{\mathrm{ref}}\) is the Stage 1 model, and the preference data are traversed only once.

\subsection{Stage 3: Verifiable Policy Optimization}\label{sec:3.4}

DPO uses only offline pairwise comparisons, its samples are limited to failure pages for which a clean sample exists, and its objective concerns only text coverage. Stage 3 therefore turns to online reinforcement learning, with three goals: (1) to keep sampling from the distribution of the current policy; (2) to encode block boundaries, classes, reading order, and Japanese-specific failure modes (reading order of vertical spreads, swallowed text, and local repetition) explicitly in the reward; and (3) to broaden coverage with real pages of more layout types. The training data consist of born-digital real pages (mainly pages with mixed text and figures and pages dense in short text, part of them with skewed-scan degradation), real pages with block-level annotations (including vertical spreads), and scored synthetic pages such as vertical spreads, municipal newsletters, vertical tables and forms, and pages of various layouts; real pages form the majority. Concretely, this stage performs Verifiable Policy Optimization with DAPO~\cite{dapo}: outputs of the current policy are sampled online, scored with the composite verifiable reward (Section~\ref{sec:3.4.2}), and used to optimize the policy (Section~\ref{sec:3.4.1}).

\subsubsection{Objective}\label{sec:3.4.1}

For each prompt \(x\), \(G\) responses \(\{y_i\}_{i=1}^{G}\) are sampled from the behavior policy \(\pi_{\theta_{\mathrm{old}}}\) and scored with rewards \(R_i = R(y_i, x) \in [0,1]\). The token-level objective of DAPO~\cite{dapo} is
\begin{gather*} \mathcal{J}(\theta) = \mathbb{E}_{x,\, \{y_i\}} \left[ \frac{1}{\sum_{i=1}^{G} |y_i|} \sum_{i=1}^{G} \sum_{t=1}^{|y_i|} \min\!\Big( \rho_{i,t}(\theta)\, \hat A_i,\; \mathrm{clip}\big(\rho_{i,t}(\theta),\, 1 - \varepsilon_{\mathrm{low}},\, 1 + \varepsilon_{\mathrm{high}}\big)\, \hat A_i \Big) \right], \\ \rho_{i,t}(\theta) = \frac{\pi_\theta(y_{i,t} \mid x, y_{i,<t})}{\pi_{\theta_{\mathrm{old}}}(y_{i,t} \mid x, y_{i,<t})} , \end{gather*}

We use Clip-Higher (\(\varepsilon_{\mathrm{high}} > \varepsilon_{\mathrm{low}}\)), additionally apply dual-clip to tokens with \(\hat A_i < 0\), and use no KL regularization.

\textbf{Advantage estimation.} The reward is first mapped linearly to \([-1,1]\) and combined with a soft overlong penalty, and the group mean is then used as the baseline:
\begin{gather*} \tilde r_i = 2R_i - 1 + R_{\mathrm{len}}(y_i), \qquad \hat A_i = \tilde r_i - \frac{1}{G} \sum_{j=1}^{G} \tilde r_j , \\ R_{\mathrm{len}}(y) = \begin{cases} 0, & |y| \le L_{\max} - L_{c} \\[2pt] \dfrac{(L_{\max} - L_{c}) - |y|}{L_{c}}, & L_{\max} - L_{c} < |y| \le L_{\max} \\[2pt] -1, & |y| > L_{\max} . \end{cases} \end{gather*}

We do not divide by the within-group standard deviation. Because the reward is continuous, many within-group differences are tiny (e.g., samples differing by only a few characters), and standardization would amplify such near-noise differences to the same magnitude as genuine success-or-failure differences. Groups with identical rewards produce no gradient and are discarded and resampled through dynamic sampling during training.

\subsubsection{Reward Design}\label{sec:3.4.2}

The reward consists of a format gate and a scoring function selected by page type:
\[ R(y, x) = \mathrm{Valid}(y) \cdot r_{\kappa(x)}(y, x), \qquad \kappa(x) \in \{\mathrm{real},\, \mathrm{block},\, \mathrm{syn}\}, \]

\(\mathrm{Valid}(y) = 0\) when the JSON is invalid, the output is truncated by the length limit, or a loop is detected (the same content appearing repeatedly, consecutive repetition of short units, counter-style repetition, or looping table rows).

\textbf{(a) Reward for real pages} (PDF text-layer reference)
\[ r_{\mathrm{real}}(y, x) = \mathrm{clip}_{[0,1]}\Big( F_\beta\big(R(y), P(y)\big) \cdot g_{\mathrm{len}}(y) \;-\; \Omega(y, x) \Big), \qquad F_\beta = \frac{(1+\beta^2)\, P R}{\beta^2 P + R}, \quad \beta > 1 . \]

Here \(R\) and \(P\) are computed as in Section~\ref{sec:3.3.1}, except that the model's own figure regions are not excluded: text that is boxed as a figure and not transcribed counts as missed. We set \(\beta > 1\) to weight recall more heavily, because missed text harms downstream applications more than extra text; the length gate \(g_{\mathrm{len}}\) decays linearly to 0 when the number of predicted characters clearly exceeds the reference, suppressing over-generation. The penalty \(\Omega = \sum_k \min(\alpha_k \psi_k, c_k)\) is the sum of individually capped terms (Table 4).

\begin{table}[H]
\centering
\caption{Penalties of the real-page reward.}
\fontsize{7}{8.5}\selectfont
\renewcommand{\arraystretch}{1.15}
\begin{tabularx}{\textwidth}{@{}>{\raggedright\arraybackslash}p{2.5cm}>{\raggedright\arraybackslash}X>{\raggedright\arraybackslash}X@{}}
\toprule
\textbf{Penalty \(\psi_k\)} & \textbf{Definition} & \textbf{Targeted failure} \\
\midrule
Long gap & Number of long gaps \(n_{\mathrm{gap}}(y)\) & Whole paragraphs or columns missed \\
Figure dominance & Share of reference characters covered by the model's own figure boxes (excluding table boxes) exceeds a threshold & The whole page of body text treated as a figure \\
Figure over text & Weighted sum of the shares of reference characters inside figure boxes that are not transcribed (swallowed) and that are transcribed (covered); the latter is not counted in node regions of organization charts and flowcharts & Unclear figure-text boundaries, text boxed as figures \\
Fabricated numbering & Number of captions / titles starting with 「図 / 表 / Figure / Table + number」 whose number does not exist in the text layer & Hallucinated figure or table titles \\
Local repetition & \(\max\!\big(0,\; \mathrm{rep}(z^{\mathrm{pred}}) - \mathrm{rep}(z^{\mathrm{ref}}) - \gamma\big)\), see the equation below & Paragraphs read twice, labels output repeatedly \\
Spread order & For landscape vertical pages with a gutter running through, the number of runs of content blocks between the left and right pages in excess of ``right page first, then left page'' & Reading back and forth across the gutter \\
Title floor & Number of title blocks falls below a fraction of the number of titles in the starting policy's greedy output & Titles merged into body text \\
\bottomrule
\end{tabularx}
\end{table}

The local repetition rate is defined as the fraction of characters covered by repeated \(n\)-grams:
\[ \mathrm{rep}(z) = \frac{1}{|z|} \left| \bigcup_{\substack{i \,:\, \exists\, i' \ne i,\; z_{i:i+n} = z_{i':i'+n}}} [\,i,\, i+n\,) \right| . \]

Subtracting the repetition rate of the reference itself avoids penalizing legitimate repetition such as name lists and repeated table headers. This term targets repeated reading that \(F_\beta\) hardly perceives: repeated text does not affect recall and only slightly lowers precision, and is therefore almost invisible in a recall-weighted \(F_\beta\).

\textbf{(b) Reward for block-annotated pages} For real pages with block-level silver labels \(\mathcal{G}(x)\) (Section~\ref{sec:2.2}), structural terms are added to the text term:
\[ r_{\mathrm{block}} = \mathrm{clip}_{[0,1]}\Big( w_{\mathrm{t}}\, F_\beta\, g_{\mathrm{len}} + w_{\mathrm{o}}\,\big(1 - \mathrm{ED}_{\mathrm{ord}}\big) + w_{\mathrm{d}}\, F_1^{\mathrm{det}} + w_{\mathrm{c}}\, \mathrm{Acc}_{\mathrm{cls}} - \Omega' \Big), \]
where \(\Omega'\) consists of the penalties in Table 4 except the title floor (classes are supervised directly by the annotations). Without reading-order annotations, the weight of the reading-order term is merged into the detection term; regions annotated as uncertain do not participate in the structural terms.

\textbf{(c) Reward for synthetic pages} (GT reference \(y^\ast\))
\[ r_{\mathrm{syn}} = \mathrm{clip}_{[0,1]}\Big( w_{\mathrm{t}}'\,\big(1 - \mathrm{NED}_{\mathrm{text}}\big) + w_{\mathrm{o}}'\,\big(1 - \mathrm{ED}_{\mathrm{ord}}\big) + w_{\mathrm{d}}'\, F_1^{\mathrm{det}} + w_{\mathrm{tab}}'\, \mathrm{TEDS} + w_{\mathrm{c}}'\, \mathrm{Acc}_{\mathrm{cls}} - \psi_{\mathrm{rep}} \Big), \]
where \(\mathrm{NED}_{\mathrm{text}}\) is the normalized edit distance between the full-page text concatenated in output order and the GT; when the GT contains no table, the TEDS weight is merged into the text term.

\subsubsection{Element Matching for Structural Terms}\label{sec:3.4.3}

The structural terms in (b) and (c) require a one-to-one correspondence between predicted blocks \(\mathcal{P}\) and reference blocks \(\mathcal{G}\). Instead of comparing by array index, we perform a globally optimal matching based on bounding boxes, so that inserting or deleting a single block does not misalign all subsequent blocks:
\[ M^\ast = \operatorname*{arg\,max}_{M \subseteq \mathcal{P} \times \mathcal{G}} \sum_{(i,j) \in M} \mathrm{IoU}(\mathbf{b}_i, \mathbf{b}^\ast_j) \quad \text{s.t. } M \text{ is one-to-one},\; \mathrm{IoU}(\mathbf{b}_i, \mathbf{b}^\ast_j) \ge \tau_{\mathrm{IoU}} \;\; \forall (i,j) \in M , \]

This problem is solved with the Hungarian algorithm. Matching is class-agnostic, and class correctness is measured separately by \(\mathrm{Acc}_{\mathrm{cls}}\):
\[ F_1^{\mathrm{det}} = \frac{2|M^\ast|}{|\mathcal{P}| + |\mathcal{G}|}, \qquad \mathrm{Acc}_{\mathrm{cls}} = \frac{1}{|M^\ast|} \sum_{(i,j)\in M^\ast} \mathbb{1}[c_i = c^\ast_j], \qquad \mathrm{ED}_{\mathrm{ord}} = \frac{\mathrm{OSA}\big(\pi_{M^\ast},\; (1,\dots,|\mathcal{G}|)\big)}{|\mathcal{G}|}, \]
where \(\pi_{M^\ast}\) is the sequence of matched reference-block indices arranged in predicted order, and OSA is the edit distance allowing adjacent transpositions; each unmatched reference block counts as one deletion, so a missing block lowers both the detection and the reading-order scores.

\subsubsection{Variance-based Pass-rate Filtering}\label{sec:3.4.4}

Group-relative advantages produce gradients only when rewards differ within a group. For each candidate page \(x\), we first generate a greedy output and several samples with the starting policy (the Stage 2 model), score them with the reward above to obtain the mean \(\mu_x\) and standard deviation \(\sigma_x\), and keep
\[ \mathcal{D}_{\mathrm{RL}} = \Big\{\, x \;:\; \sigma_x > \sigma_{\mathrm{floor}}^{(p)} \;\;\vee\;\; \mu_{\mathrm{lo}} \le \mu_x \le \mu_{\mathrm{hi}}^{(p)} \,\Big\} \setminus \mathcal{X}_{\mathrm{fig}} . \]

The first condition selects pages that already show within-group differences. The second keeps pages whose mean reward lies in an intermediate range: such pages may have zero variance on the few samples drawn at selection time but can still diverge under the larger number of samples drawn during training, while truly indistinguishable groups are removed by dynamic sampling during training. Thresholds are calibrated per data pool \(p\). On real pages with mixed text and figures or dense short text, failures often amount to missing only one or two short blocks, so within-group differences are small and a uniform \(\sigma_{\mathrm{floor}}\) would filter out almost all such pages; we therefore set a lower floor for these pools, and \(\mu_{\mathrm{hi}}\) is higher for synthetic pages than for real pages. \(\mathcal{X}_{\mathrm{fig}}\) excludes two kinds of pages with unreliable references: pages where the greedy output's own figure boxes cover most of the reference text, and chart-dense pages where candidates show substantial figure-over-text coverage (mostly because chart text is missing the in-figure flag in the text layer).

\section{Evaluation}\label{sec:4}

\subsection{Benchmarks and Metrics}\label{sec:4.1}

\begin{itemize}

\item \textbf{OmniDocBench-JASyn}~\cite{jasyn} contains 518 synthetic Japanese document pages in the OmniDocBench~\cite{omni} format, covering 14 layouts (vertical books, textbooks, reports, slides, press releases, manuals, magazines, academic papers, two-column documents, handwritten notes, lab notebooks, exam papers, and horizontal and vertical newspapers), with 7,288 text blocks, 1,544 titles, 406 tables, and 107 display formulas in total. Evaluation follows the end-to-end protocol of OmniDocBench (quick\_match): the text edit distance is the mean of per-page normalized edit distances, tables are evaluated with TEDS, and formulas with CDM; the reading-order edit distance is also reported but not included in Overall, which is defined as \texttt{Overall = ((1 $-$ TextED) $\times$ 100 + TEDS $\times$ 100 + CDM $\times$ 100) / 3}.
  
\item \textbf{VJRODa}~\cite{vjroda} consists of real vertically written Japanese documents (announcements, newspapers, etc.). Of the original 100 pages, the source URLs of 11 are no longer available, leaving 89 evaluated pages. The official scoring script is used: both sides are NFKC-normalized and stripped of all whitespace, and the header / footer / caption tags are removed from the GT while their content is kept; CER is the mean of per-page edit distance divided by reference length (unbounded, and above 1 under over-generation); BLEU is corpus BLEU over characters.
  
\item \textbf{JaWildText handwriting\_ocr}~\cite{jwt} contains 1,065 photographs of handwritten text on paper, tablets, and whiteboards. Evaluation follows the llm-jp-eval-mm~\cite{evalmm} protocol\footnote{During evaluation we found that the original implementation of llm-jp-eval-mm had a reading-order problem when concatenating reference texts: the reference texts of vertical samples were not concatenated in the correct reading order. We fixed this (\href{https://github.com/llm-jp/llm-jp-eval-mm/commit/677ebdd627d9fbb3ea87693f24cc4e6d97c4a799}{llm-jp/llm-jp-eval-mm@677ebdd}), and all JaWildText results in this report are based on the fixed implementation. }, with the metric being the mean of per-sample max(0, 1 $-$ CER); the reference text is classified as horizontal (772 images) or vertical (293 images) by the geometry of the line polygons, concatenated in reading order, NFKC-normalized, and stripped of whitespace other than line breaks.

\end{itemize}

The structured JSON output of our model is converted into the input format of each benchmark by a unified adapter: into Markdown on OmniDocBench-JASyn (figures dropped, formulas wrapped in \texttt{\$\$}, tables kept as HTML), and on VJRODa and JaWildText by joining non-figure blocks in output order with line breaks, keeping only cell text for tables.

\subsection{Compared Models}\label{sec:4.2}

We select baselines from three categories; the inference settings of each model are given in Appendix~\ref{sec:A}.

\begin{itemize}

\item \textbf{General-purpose vision-language models.} OCR of complex Japanese documents requires handling the reading order of vertical writing, multi-column layouts, and two-page spreads together with a very large character set, and lightweight general-purpose VLMs generally perform poorly on this task. We therefore select strong large general-purpose models: Qwen3.8-27B and Qwen3.8-Flash-Next~\cite{qwen38}, gemma-4-31B-it~\cite{gemma}, and Nemotron-3-Nano-Omni-30B-A3B-Reasoning~\cite{nemo}.
  
\item \textbf{Specialized document parsing models.} MinerU2.5-Pro~\cite{mineru}, PaddleOCR-VL-1.6~\cite{paddle}, Xiaomi-OCR-0~\cite{xiaomi}, GLM-OCR~\cite{glm}, DeepSeek-OCR-2~\cite{dsocr2}, TeleOCR~\cite{teleocr}, and Infinity-Parser2-Flash / Pro~\cite{infinity2} are currently the leading open-source document parsing models. Except for Infinity-Parser2-Pro (35B-A3B), they have 0.8B--3B parameters, comparable in scale to our model. We also include the commercial document OCR service MistralOCR-4.1~\cite{mistral}.
  
\item \textbf{Japanese document OCR models.} YomiToku~\cite{yomi}, sarashina2.2-ocr~\cite{sara}, and Stockmark-Nemotron-3-Nano-Omni-JapanDocReader~\cite{jdr} are currently the leading Japanese document OCR models, representing three approaches: a multi-module pipeline, a small end-to-end model, and a large reasoning model.

\end{itemize}

\subsection{Main Results}\label{sec:4.3}

\begin{table}[H]
\centering
\caption{Results on OmniDocBench-JASyn. \textbf{Bold}: best; \underline{underline}: second.}
\fontsize{8}{10}\selectfont
\renewcommand{\arraystretch}{1.15}
\resizebox{\textwidth}{!}{%
\begin{tabular}{lcccccc}
\toprule
\textbf{Model} & \textbf{Params} & \textbf{Overall$\uparrow$} & \textbf{Text ED$\downarrow$} & \textbf{Table TEDS$\uparrow$} & \textbf{Formula CDM$\uparrow$} & \textbf{Reading Order$\downarrow$} \\
\midrule
\rowcolor{groupgray}\multicolumn{7}{l}{\textit{General-purpose vision-language models}} \\
Qwen3.8-Flash-Next & 125B-A6B & 91.64 & 0.0894 & \textbf{95.22} & 88.65 & 0.1856 \\
Qwen3.8-27B & 27B & 88.83 & 0.1160 & 92.21 & 85.88 & 0.2292 \\
gemma-4-31B-it & 31B & 81.42 & 0.1943 & 83.10 & 80.60 & 0.2598 \\
Nemotron-3-Nano-Omni-30B-A3B-Reasoning & 30B-A3B & 70.43 & 0.3474 & 71.71 & 74.23 & 0.4157 \\
\rowcolor{groupgray}\multicolumn{7}{l}{\textit{Specialized document parsing models}} \\
MistralOCR-4.1 & API & \underline{93.07} & \underline{0.0739} & 93.74 & \textbf{92.87} & \textbf{0.1258} \\
Xiaomi-OCR-0 & 0.8B & 85.30 & 0.2130 & 88.70 & 88.48 & 0.2855 \\
MinerU2.5-Pro-2605 & 1.2B & 92.08 & 0.0839 & 92.73 & 91.91 & \underline{0.1455} \\
PaddleOCR-VL-1.6 & 0.9B & 81.38 & 0.3161 & 85.74 & 90.01 & 0.3262 \\
GLM-OCR & 0.9B & 78.91 & 0.3325 & 88.02 & 81.96 & 0.3332 \\
DeepSeek-OCR-2 & 3B-A0.57B & 75.28 & 0.2605 & 73.94 & 77.93 & 0.3694 \\
TeleOCR & 1.4B & 85.20 & 0.1938 & 84.14 & 90.84 & 0.2305 \\
Infinity-Parser2-Flash & 2B & 81.49 & 0.1453 & 78.07 & 80.95 & 0.2207 \\
Infinity-Parser2-Pro & 35B-A3B & 88.11 & 0.1113 & 91.81 & 83.64 & 0.1843 \\
\rowcolor{groupgray}\multicolumn{7}{l}{\textit{Japanese document OCR models}} \\
sarashina2.2-ocr & 3B & 80.96 & 0.1726 & 85.50 & 74.65 & 0.2531 \\
YomiToku 0.16.2 & pipeline & 50.57 & 0.0985 & 61.54 & 0.00$^{\dagger}$ & 0.2629 \\
Stockmark-Nemotron-3-Nano-Omni-JapanDocReader & 30B-A3B & 87.67 & 0.1712 & 87.25 & \textbf{92.87} & 0.2366 \\
\midrule
Stockmark-OCR (ours) & 0.8B & \textbf{93.58} & \textbf{0.0579} & \underline{93.89} & 92.63 & 0.1925 \\
\bottomrule
\end{tabular}
}
\par\smallskip
{\scriptsize\raggedright $^{\dagger}$YomiToku does not output formulas, so its CDM is recorded as 0.\par}
\end{table}

\textbf{OmniDocBench-JASyn.} Stockmark-OCR achieves the best Overall (93.58) and text edit distance (0.0579) among all models: 1.5 points above MinerU2.5-Pro (92.08), which has 1.5 times as many parameters, 4.8 points above Qwen3.8-27B, and 8.3 points above Xiaomi-OCR-0, which is also based on Qwen3.5-0.8B. Its formula CDM (92.63) is below JapanDocReader and MistralOCR-4.1 (both 92.87), and its table TEDS (93.89) is second only to Qwen3.8-Flash-Next. Its reading-order edit distance (0.1925) is better than that of the other 12 baselines and close to that of Qwen3.8-Flash-Next (0.1856) and Infinity-Parser2-Pro (0.1843), both far larger models; MistralOCR-4.1 (0.1258) and MinerU2.5-Pro (0.1455) are better on this metric, which is one of the main directions for future improvement of our model. By layout, the per-page reading-order ED is highest for reports, textbooks, horizontal newspapers, and slides (0.21--0.23) and lowest for two-column documents (0.12), indicating that errors concentrate on pages with interleaved text and figures and multiple side-by-side regions.

\begin{table}[H]
\centering
\caption{Results on VJRODa (89 pages). \textbf{Bold}: best; \underline{underline}: second.}
\fontsize{8}{10}\selectfont
\renewcommand{\arraystretch}{1.15}
\begin{tabular}{lccc}
\toprule
\textbf{Model} & \textbf{Params} & \textbf{CER$\downarrow$} & \textbf{BLEU$\uparrow$} \\
\midrule
\rowcolor{groupgray}\multicolumn{4}{l}{\textit{General-purpose vision-language models}} \\
Qwen3.8-Flash-Next & 125B-A6B & \underline{0.0680} & 94.04 \\
Qwen3.8-27B & 27B & 0.0826 & 91.67 \\
gemma-4-31B-it & 31B & 1.0420 & 28.20 \\
Nemotron-3-Nano-Omni-30B-A3B-Reasoning & 30B-A3B & 0.6054 & 54.51 \\
\rowcolor{groupgray}\multicolumn{4}{l}{\textit{Specialized document parsing models}} \\
MistralOCR-4.1 & API & 0.1193 & 90.45 \\
Xiaomi-OCR-0 & 0.8B & 0.1631 & 88.37 \\
MinerU2.5-Pro-2605 & 1.2B & 0.2870 & 88.01 \\
PaddleOCR-VL-1.6 & 0.9B & 0.1301 & 93.41 \\
GLM-OCR & 0.9B & 0.2299 & 82.58 \\
DeepSeek-OCR-2 & 3B-A0.57B & 2.4812 & 10.83 \\
TeleOCR & 1.4B & 0.7035 & 63.63 \\
Infinity-Parser2-Flash & 2B & 0.3891 & 64.64 \\
Infinity-Parser2-Pro & 35B-A3B & 0.1200 & 90.92 \\
\rowcolor{groupgray}\multicolumn{4}{l}{\textit{Japanese document OCR models}} \\
sarashina2.2-ocr & 3B & 0.0863 & 91.69 \\
YomiToku 0.16.2 & pipeline & 0.0715 & \textbf{97.15} \\
Stockmark-Nemotron-3-Nano-Omni-JapanDocReader & 30B-A3B & 0.3175 & 68.78 \\
\midrule
Stockmark-OCR (ours) & 0.8B & \textbf{0.0628} & \underline{96.27} \\
\bottomrule
\end{tabular}
\end{table}

\textbf{VJRODa.} Our model reaches a CER of 0.0628, the only model below 0.065, and all 89 pages terminate normally without runaway output. Document parsing models trained mainly on Chinese and English degrade markedly on vertical documents (GLM-OCR 0.230, MinerU2.5-Pro 0.287, Xiaomi-OCR-0 0.163, TeleOCR 0.704, Infinity-Parser2-Flash 0.389); the strongest of them, Infinity-Parser2-Pro (0.120), and the commercial MistralOCR-4.1 (0.119) still have about twice the CER of our model; DeepSeek-OCR-2 reaches a CER of 2.48, with some pages caught in loops and another 20 pages empty after grounding tags are removed. Among general-purpose VLMs, gemma-4-31B-it has a CER above 1, indicating substantial over-generation. YomiToku, designed specifically for Japanese, is strong at vertical recognition (CER 0.0715, and the highest BLEU of 97.15), close to our model.

\begin{table}[H]
\centering
\caption{Results on JaWildText handwriting\_ocr (1$-$CER). Horizontal / vertical are determined by line-polygon geometry (as in llm-jp-eval-mm). \textbf{Bold}: best; \underline{underline}: second.}
\fontsize{8}{10}\selectfont
\renewcommand{\arraystretch}{1.15}
\resizebox{\textwidth}{!}{%
\begin{tabular}{lcccc}
\toprule
\textbf{Model} & \textbf{Params} & \textbf{All (1,065)$\uparrow$} & \textbf{Horizontal (772)$\uparrow$} & \textbf{Vertical (293)$\uparrow$} \\
\midrule
\rowcolor{groupgray}\multicolumn{5}{l}{\textit{General-purpose vision-language models}} \\
Qwen3.8-Flash-Next & 125B-A6B & \textbf{0.9654} & \textbf{0.9698} & \textbf{0.9537} \\
Qwen3.8-27B & 27B & \underline{0.9513} & \underline{0.9621} & \underline{0.9229} \\
gemma-4-31B-it & 31B & 0.9120 & 0.9166 & 0.8999 \\
Nemotron-3-Nano-Omni-30B-A3B-Reasoning & 30B-A3B & 0.9037 & 0.9121 & 0.8815 \\
\rowcolor{groupgray}\multicolumn{5}{l}{\textit{Specialized document parsing models}} \\
MistralOCR-4.1 & API & 0.8127 & 0.8222 & 0.7878 \\
Xiaomi-OCR-0 & 0.8B & 0.8510 & 0.8590 & 0.8299 \\
MinerU2.5-Pro-2605 & 1.2B & 0.7587 & 0.7732 & 0.7206 \\
PaddleOCR-VL-1.6 & 0.9B & 0.8318 & 0.8355 & 0.8222 \\
GLM-OCR & 0.9B & 0.8132 & 0.8149 & 0.8086 \\
DeepSeek-OCR-2 & 3B-A0.57B & 0.5089 & 0.6208 & 0.2140 \\
TeleOCR & 1.4B & 0.4197 & 0.4615 & 0.3097 \\
Infinity-Parser2-Flash & 2B & 0.8639 & 0.8810 & 0.8190 \\
Infinity-Parser2-Pro & 35B-A3B & 0.9120 & 0.9186 & 0.8948 \\
\rowcolor{groupgray}\multicolumn{5}{l}{\textit{Japanese document OCR models}} \\
sarashina2.2-ocr & 3B & 0.5243 & 0.5589 & 0.4331 \\
YomiToku 0.16.2 & pipeline & 0.9069 & 0.9181 & 0.8776 \\
Stockmark-Nemotron-3-Nano-Omni-JapanDocReader & 30B-A3B & 0.9069 & 0.9130 & 0.8911 \\
\midrule
Stockmark-OCR (ours) & 0.8B & 0.8849 & 0.8901 & 0.8710 \\
\bottomrule
\end{tabular}
}
\end{table}

\textbf{JaWildText handwriting.} Our model scores 0.8849, the highest among end-to-end document parsing models with up to 3B parameters (Infinity-Parser2-Flash 0.8639, Xiaomi-OCR-0 0.8510, PaddleOCR-VL-1.6 0.8318, GLM-OCR 0.8132, MinerU2.5-Pro 0.7587, sarashina2.2-ocr 0.5243, DeepSeek-OCR-2 0.5089, TeleOCR 0.4197), but below the large general-purpose VLMs (Qwen3.8-Flash-Next 0.9654, Qwen3.8-27B 0.9513, gemma-4-31B-it 0.9120), the 35B-A3B document parsing model Infinity-Parser2-Pro (0.9120), YomiToku (0.9069), and JapanDocReader (0.9069). By writing direction, our model scores 0.8901 on horizontal and 0.8710 on vertical samples: the vertical result is close to YomiToku (0.8776) and clearly above the other end-to-end document parsing models of comparable scale (Xiaomi-OCR-0 0.8299, PaddleOCR-VL-1.6 0.8222, Infinity-Parser2-Flash 0.8190, MinerU2.5-Pro 0.7206), and below only Infinity-Parser2-Pro (0.8948) among document parsing models; the drop from horizontal to vertical is only 0.019, smaller than that of Qwen3.8-27B (0.039) and YomiToku (0.041), indicating that the gap stems mainly from recognizing handwritten glyphs rather than from vertical reading order. We attribute this mainly to the fact that \textbf{all handwriting training data are synthetic}: the roughly 23,000 handwritten pages in Stage 1 are rendered by the data engine, and their handwriting diversity (personal writing habits, cursive strokes, and sloppiness), writing media (whiteboards, tablets, ruled or dotted paper), and capture conditions (finger occlusion, perspective, and shadows) differ markedly from real photographs, while the real pages used in Stages 2 and 3 are all printed PDFs without handwriting. The results in Table 8 support this explanation: DPO and DAPO substantially improve OmniDocBench-JASyn and VJRODa, whereas JaWildText remains almost unchanged across the three stages (0.8838 $\rightarrow$ 0.8849). In contrast, general-purpose VLMs have seen large amounts of real handwriting images during pretraining and therefore have an advantage on this benchmark.

\subsection{Ablation Study}\label{sec:4.4}

\subsubsection{Training Stages}\label{sec:4.4.1}

\begin{table}[H]
\centering
\caption{Stage-wise ablation under the same evaluation settings as Tables 5--7. \ding{51} indicates that the stage is included; the last row (all three stages) is Stockmark-OCR. The third row is DAPO started directly from the Stage 1 model without Stage 2, with the same RL data, reward, and hyperparameters as Stage 3 (reference block statistics of the class guard and the figure-page filtering recomputed with the Stage 1 model), taking the checkpoint at the end of training.}
\fontsize{8}{10}\selectfont
\renewcommand{\arraystretch}{1.15}
\resizebox{\textwidth}{!}{%
\begin{tabular}{lcccccccccc}
\toprule
\makecell{\bfseries Stage 1\\SFT} & \makecell{\bfseries Stage 2\\DPO} & \makecell{\bfseries Stage 3\\DAPO} & \makecell{\bfseries OmniDocBench-JASyn\\Overall$\uparrow$} & \makecell{\bfseries Text\\ED$\downarrow$} & \makecell{\bfseries Table\\TEDS$\uparrow$} & \makecell{\bfseries Formula\\CDM$\uparrow$} & \makecell{\bfseries Reading\\Order$\downarrow$} & \makecell{\bfseries VJRODa\\CER$\downarrow$} & \makecell{\bfseries VJRODa\\BLEU$\uparrow$} & \makecell{\bfseries JaWildText\\1$-$CER$\uparrow$} \\
\midrule
\ding{51} & -- & -- & 90.58 & 0.0661 & 91.40 & 86.96 & 0.1984 & 0.0750 & 95.44 & 0.8838 \\
\ding{51} & \ding{51} & -- & 93.44 & 0.0588 & 93.47 & \textbf{92.72} & 0.1953 & 0.0708 & \textbf{96.61} & 0.8846 \\
\ding{51} & -- & \ding{51} & 92.51 & 0.0665 & 92.45 & 91.72 & 0.1989 & 0.0764 & 94.10 & 0.8841 \\
\midrule
\ding{51} & \ding{51} & \ding{51} & \textbf{93.58} & \textbf{0.0579} & \textbf{93.89} & 92.63 & \textbf{0.1925} & \textbf{0.0628} & 96.27 & \textbf{0.8849} \\
\bottomrule
\end{tabular}
}
\end{table}

\textbf{DPO brings the largest gain.} DPO improves Overall by 2.86, including +5.8 formula CDM, +2.1 table TEDS, and $-$0.0073 text ED. Notably, the real-page preference pairs of DPO evaluate only text coverage, and the gains on tables and formulas stem largely from fewer loops and truncations: on OmniDocBench-JASyn, the SFT model hits the length limit on 6 pages and scores a CDM of 0 on 7 formulas, which DPO reduces to 2 pages and 0 formulas, respectively.

\textbf{DAPO brings further improvement.} DAPO brings a small further gain on OmniDocBench-JASyn (Overall +0.14, TEDS +0.42) and a more pronounced improvement on real vertical documents (VJRODa CER from 0.0708 to 0.0628). Paired per-page bootstrap tests show that, relative to Stage 2, Stage 3 significantly improves only table TEDS on OmniDocBench-JASyn, while the changes in text and reading-order ED are not significant; its gains lie mainly in real pages and block granularity.

\textbf{DAPO cannot replace DPO.} Running DAPO directly from the Stage 1 model improves formula CDM by 4.8 and Overall by 1.93, but neither text ED (0.0661 $\rightarrow$ 0.0665) nor VJRODa CER (0.0750 $\rightarrow$ 0.0764) improves, and its Overall (92.51) is below both settings that include DPO; two intermediate checkpoints during training have even lower Overall (91.41 and 92.46). Paired per-page bootstrap tests show that its text ED is significantly worse than both Stage 2 and Stage 3, its table TEDS is significantly worse than Stage 3, and it merges more blocks than Stage 3. We believe that the Stage 1 model produces more invalid JSON and loops on the RL training pages and has fewer pages with within-group reward variance (60\% of pages with $\sigma$ > 0.02, versus 70\% after DPO), so the early DAPO updates are spent mainly on repairing the format; only after DPO removes these failures can DAPO improve fine-grained text and structure.

\textbf{JaWildText remains essentially flat across the three stages} (0.8838 $\rightarrow$ 0.8849). Handwriting data appear only in Stage 1 and are entirely synthetic, and the later two stages use only printed real pages and synthetic pages.

\subsubsection{On-Policy Preference Data: Source of Positives}\label{sec:4.4.2}

\begin{table}[H]
\centering
\caption{Ablation on the source of positives in the preference data (on-policy samples vs. references) under the same evaluation settings as Tables 5--7; all settings start from the Stage 1 model and include only Stage 2. The two DPO rows use the same preference pairs, the same negatives, and the same hyperparameters, and differ only in the positives; the last row is the second row of Table 8.}
\fontsize{8}{10}\selectfont
\renewcommand{\arraystretch}{1.15}
\resizebox{\textwidth}{!}{%
\begin{tabular}{lcccccccc}
\toprule
\textbf{Stage 2 positive \(y^{+}\)} & \makecell{\bfseries OmniDocBench-JASyn\\Overall$\uparrow$} & \makecell{\bfseries Text\\ED$\downarrow$} & \makecell{\bfseries Table\\TEDS$\uparrow$} & \makecell{\bfseries Formula\\CDM$\uparrow$} & \makecell{\bfseries Reading\\Order$\downarrow$} & \makecell{\bfseries VJRODa\\CER$\downarrow$} & \makecell{\bfseries VJRODa\\BLEU$\uparrow$} & \makecell{\bfseries JaWildText\\1$-$CER$\uparrow$} \\
\midrule
--- (Stage 1, no DPO) & 90.58 & 0.0661 & 91.40 & 86.96 & 0.1984 & 0.0750 & 95.44 & 0.8838 \\
Reference text (synthetic: GT; real: text-layer corrected) & 91.33 & 0.0627 & 91.70 & 88.56 & 0.2049 & 0.0827 & 96.59 & 0.8764 \\
\midrule
Model's own samples (on-policy, ours) & \textbf{93.44} & \textbf{0.0588} & \textbf{93.47} & \textbf{92.72} & \textbf{0.1953} & \textbf{0.0708} & \textbf{96.61} & \textbf{0.8846} \\
\bottomrule
\end{tabular}
}
\end{table}

The preference pairs of Section~\ref{sec:3.3} take the best candidate among the model's own samples as the positive. A natural alternative is to use the reference text directly as the positive: the reference is more accurate in content, and the gap between positive and negative is larger. To test this design choice, we keep the preference pairs, negatives, and training settings unchanged and only replace the positives with reference text. For synthetic pages, the positive is replaced by the rendered GT; for real pages, which lack complete GT, the positive is the output corrected with the text layer, i.e., the block partition, classes, bounding boxes, and reading order of the original positive are kept, and text blocks receive local character-level corrections from the text-layer spans inside each block (accepting only substitutions, insertions, and deletions of a few characters), while tables, formulas, and figures are left unchanged. Real-page positives constructed in this way score slightly higher than the original positives on the text-layer metrics of Section~\ref{sec:3.3.1} (character recall 0.969 $\rightarrow$ 0.973) and differ little from them; the difference between the two settings therefore comes mainly from synthetic pages.

\textbf{Reference positives are inferior to on-policy positives across the board.} With reference positives, the preference accuracy during training is higher (0.85 versus 0.78 for on-policy over the last 15 steps), but Overall is only 91.33 (93.44 for on-policy), and table TEDS, formula CDM, reading-order ED, VJRODa CER, and JaWildText are all worse; VJRODa CER and JaWildText are even worse than the Stage 1 model without DPO. Paired per-page bootstrap tests show that, relative to on-policy positives, reference positives are significantly worse on JaWildText, VJRODa CER, table TEDS and reading-order ED of OmniDocBench-JASyn, and significantly better on none; relative to the Stage 1 model, they bring no significant improvement either. Midway through training the two settings differ only slightly, and the gap widens as training proceeds.

We attribute this to the mismatch between reference positives and the policy distribution. Reference text differs from the model's own outputs in block segmentation, format, and wording, and has low probability under the current policy (the SFT loss on positives is about 0.013--0.020 higher throughout training). Preference pairs are therefore easier to separate, but partly on the basis of whether an output resembles the reference text rather than on output quality itself. The implicit rewards corroborate this: over the last 15 steps, the log-likelihood ratio of reference positives is 21.7 (33.1 for on-policy) and that of negatives is $-$5.4 (16.9 for on-policy), i.e., reference positives themselves improve less, and the preference margin is obtained mainly by pushing down the negatives. In contrast, on-policy positives and negatives come from the same policy, their differences concentrate on the failures themselves (missed text, loops, and swallowed text), and the DPO updates concentrate on these failures accordingly. This result supports the design of Section~\ref{sec:3.3}, which corrects the model's bad samples with its own good ones.

\section{Conclusion}\label{sec:5}

We have presented Stockmark-OCR, a 0.8B-parameter structured OCR model for complex Japanese documents. On the data side, failure-driven render-as-annotation synthesis provides GT that matches the image character by character for complex Japanese layouts such as vertical typesetting, two-page spreads, warichū, furigana, and handwriting, and is continuously iterated according to the model's failure patterns; on about 600K synthetic pages, curriculum learning gradually builds the output format and recognition ability by difficulty. On the post-training side, verifiable preference and policy optimization uses the born-digital PDF text layer and the rendered GT as verifiable references, performing Verifiable Preference Optimization with DPO on on-policy preference data and then Verifiable Policy Optimization with DAPO; without human transcription of real pages, it corrects the SFT model's missed text, loops, and swallowed text on real pages and encodes Japanese-specific failure modes such as the reading order of vertical spreads, local repetition, and figure-over-text in the reward. With far fewer parameters than the compared models, our model achieves the best overall results on OmniDocBench-JASyn and VJRODa (OmniDocBench-JASyn Overall 93.58, VJRODa CER 0.0628).

Future work includes four directions: (1) real handwriting data: collecting and annotating photographs of real handwritten notes, whiteboards, and forms to complement the training data, which currently rely entirely on synthetic handwriting; (2) annotated real documents: beyond text-layer references, introducing block-level data on real pages annotated by humans or high-quality models (block boundaries, classes, reading order, and table structure) to directly supervise layout structure and reading order on real pages; (3) transcription of text inside figures: adding structured output of text inside figure blocks (e.g., chart labels and in-figure annotations) without disturbing the reading order of the main text; (4) retraining SFT and reinforcement learning on these data and scaling to larger models.

\clearpage
\appendix

\section{Inference Settings for Evaluation}\label{sec:A}

Output conversion for general-purpose VLMs: on OmniDocBench-JASyn, a unified JSON-structured prompt is used (241 tokens, reproduced below); thinking content before \texttt{</think>} and code fences are removed from the output, which is then converted to Markdown (titles and body as plain text, tables kept as HTML, formulas wrapped in \texttt{\$\$}); when JSON parsing fails, the raw output is scored directly. On VJRODa, the benchmark's native prompt 「この画像内のテキストを日本語の読み順に従って全て出力してください。出力は画像内のテキストのみとしてください。」 is used, and on JaWildText the official prompt 「OCR:\textbackslash{}n画像内の文字をすべて読んでください。 改行されている部分には必ず\textbackslash{}nを挿入してください。」. For specialized OCR models, the Markdown output on VJRODa / JaWildText is converted to plain text after removing bbox markers, HTML tags, and Markdown symbols.

\begin{Shaded}
\begin{Highlighting}
画像に含まれるドキュメントの構造をJSON形式で抽出してください。
出力フォーマット:
\{
  "document_structure": [
    \{
      "class": "title" | "heading" | "text" | "table" | "list" | "picture" | "formula",
      "bbox": [x1, y1, x2, y2],
      "contents": "title, heading, text, list : OCR文字, table : html table, picture: 画像の詳細説明", formula: 数式のlatex表記
      "caption": "pictureに紐づくキャプションの文字"
    \}
  ]
\}
classの種類: title（タイトル）、heading（見出し）、text（本文）、table（表）、list（リスト）、picture（画像）、formula(数式)
bboxは左上(x1,y1)と右下(x2,y2)の座標です。
bboxの座標系は0-1000の相対座標です。
listの順番は読み順に従ってください。
Return ONLY the JSON object. No markdown, no extra commentary.
\end{Highlighting}
\end{Shaded}

\begin{table}[H]
\centering
\caption{Inference settings of each model.}
\fontsize{6.1}{7.2}\selectfont
\renewcommand{\arraystretch}{1.1}
\begin{tabularx}{\textwidth}{@{}>{\raggedright\arraybackslash}p{2.5cm}>{\raggedright\arraybackslash}X>{\raggedright\arraybackslash}X>{\raggedright\arraybackslash}X>{\raggedright\arraybackslash}X@{}}
\toprule
\textbf{Model} & \textbf{Weights / service} & \textbf{Inference engine} & \textbf{Sampling and length} & \textbf{Prompt / pipeline} \\
\midrule
Qwen3.8-Flash-Next & Qwen/Qwen3.8-Flash-Next & vLLM (qwen38-flash-next image), TP4 + expert parallel, reasoning-parser qwen3, max\_model\_len 49,152 & thinking on (reasoning\_effort xhigh); T 1.0, top-p 0.95, top-k 20, max\_tokens 32,768 & OmniDocBench-JASyn: structured prompt (above); VJRODa: native prompt \\
Qwen3.8-27B & Qwen/Qwen3.8-27B & vLLM, TP2 (JWT: nightly, TP1) & same as above & OmniDocBench-JASyn: structured prompt (above); VJRODa / JWT: native / official prompt \\
gemma-4-31B-it & google/gemma-4-31B-it & vLLM nightly, TP1, reasoning-parser gemma4 & thinking on; T 1.0, top-p 0.95, top-k 64, max\_tokens 32,768 & same as above \\
Nemotron-3-Nano-Omni-30B-A3B-Reasoning & nvidia/Nemotron-3-Nano-Omni-30B-A3B-Reasoning-BF16 & vLLM nightly (OmniDocBench-JASyn offline; VJRODa serve + thinking-budget logits processor) & thinking on; T 0.6, top-p 0.95; max\_tokens 20,480, thinking budget 16,384 + 1,024 & same as above \\
MistralOCR-4.1 & Mistral OCR API & --- (hosted service) & API defaults & One request per page image; \texttt{table\_format}: html, \texttt{include\_image\_base64}: false, \texttt{include\_blocks}: false; page Markdown output (tables in HTML) \\
Xiaomi-OCR-0 & xiaomi-research/Xiaomi-OCR-0 & official evaluation pipeline + vLLM; 2-stage: PaddleX 3.7.2 PP-DocLayoutV3 (threshold 0.25) $\rightarrow$ block-wise recognition & T 0, top-p 0.8, max\_tokens 16,384, thinking off; retry on repetition (presence 1.5) & default prompts of the official 2-stage pipeline \\
MinerU2.5-Pro-2605 & opendatalab/MinerU2.5-Pro-2605-1.2B & vLLM offline engine + mineru-vl-utils (MinerULogitsProcessor) & client defaults: greedy, no\_repeat\_ngram 100 & two-step: layout detection $\rightarrow$ block-wise recognition; page Markdown generated by json2md \\
PaddleOCR-VL-1.6 & PaddlePaddle/PaddleOCR-VL-1.6 & vLLM 0.21.0 serve; paddleocr 3.7.0 / paddlex 3.7.2 & pipeline v1.6 defaults & PP-DocLayoutV3 layout + block-wise VL recognition; markdown\_texts used \\
GLM-OCR & zai-org/GLM-OCR & official \texttt{glmocr} SDK 0.1.5 + vLLM 0.26.0 serve (max\_model\_len 16,384; MTP speculative decoding not used) & T 0, top-k 1, top-p 1e-5, repetition penalty 1.1, max\_tokens 8,192; smart-resize to multiples of 28, close to the original resolution in practice & doc (main results): PP-DocLayoutV3 layout detection (threshold 0.3) $\rightarrow$ regions recognized in parallel with \texttt{Text / Table / Formula Recognition:} $\rightarrow$ Markdown assembled by the SDK (tables in HTML, image regions as placeholders, headers, footers, and similar regions dropped). plain: one request per page with \texttt{Text Recognition:} \\
DeepSeek-OCR-2 & deepseek-ai/DeepSeek-OCR-2 & vLLM 0.26.0 offline (\texttt{DeepseekOCR2ForCausalLM}, max\_model\_len 8,192), settings as in the official batch evaluation script & T 0, max\_tokens 8,192, no repetition penalty; no-repeat n-gram 40 (window 90, excluding \texttt{<td>} / \texttt{</td>}); dynamic cropping: 1024 $\times$ 1024 global view + 2--6 local views of 768 $\times$ 768 & doc (main results): \texttt{<|grounding|>Convert the document to markdown.}, official post-processing removes grounding tags and formula numbers. plain: \texttt{Free OCR.} \\
TeleOCR & StarDoc-AI/TeleOCR & official pipeline (\texttt{infer.py}, \texttt{vllm-async-engine} with its vLLM 0.11.0 plugin, max\_model\_len 16,384) & repository defaults: greedy (T 0, top-k 1), no-repeat n-gram 100; presence penalty 1.0, frequency penalty 0.05 (text / formula) or 0.005 (table) & \texttt{LAYOUT\_MODE=Detection}: layout analysis by the model, then region-type prompts; page Markdown (image links removed for VJRODa / JWT); no plain OCR mode \\
Infinity-Parser2-Flash / Pro & infly/Infinity-Parser2-Flash, -Pro & vLLM 0.21.0 serve, reasoning-parser qwen3, max\_model\_len 65,536 & thinking off (official backend default); T 0, max\_tokens 32,768 & native \texttt{doc2json} prompt; JSON elements $\rightarrow$ page Markdown (figures dropped, HTML tables, \texttt{\$\$} formulas) $\rightarrow$ plain text for VJRODa / JWT \\
sarashina2.2-ocr & sbintuitions/sarashina2.2-ocr & transformers 4.57.1 & greedy (T 0, top-p 0.95), repetition penalty 1.2, max\_new\_tokens 6,000 & image only, no text prompt; converted to plain text after removing bbox markers \\
YomiToku 0.16.2 & standard models (not lite) & official CLI: DBNet v2 detection + PARSeq recognition + RT-DETRv2 layout / table & deterministic; repetition stop on, reading order auto & JSON rendered offline to Markdown (HTML tables, \texttt{--figure\_letter} keeps text inside figures; same variant on all three benchmarks, no dewarp) \\
Stockmark-Nemotron-3-Nano-Omni-JapanDocReader & stockmark/Stockmark-Nemotron-3-Nano-Omni-JapanDocReader & same as Nemotron-3-Nano-Omni & same as Nemotron-3-Nano-Omni & OmniDocBench-JASyn: structured prompt (above); VJRODa: training-time prompt $\rightarrow$ JSON $\rightarrow$ reading-order text; JWT: official prompt \\
\midrule
Stockmark-OCR & stockmark/Stockmark-OCR & vLLM (bf16, max\_model\_len 16,384, max-num-seqs 16) & greedy (T 0, top-p 1.0), repetition penalty 1.0, max\_tokens 8,192, thinking off & \texttt{STMK OCR}; the client first resizes the image with smart\_resize to 2.5--3.6 MP; JSON converted to each benchmark's format by the adapter \\
\bottomrule
\end{tabularx}
\end{table}

\section{Prompt of Stockmark-OCR}\label{sec:B}

At inference, the user message contains only an image and the following text:

\begin{center}\texttt{STMK OCR}\end{center}

This is a three-token task identifier rather than a natural-language instruction. The output specification (class definitions, the bbox coordinate system, HTML for tables and LaTeX for formulas, vertical reading order, no transcription of ruby or text inside figures, block granularity of paragraphs and lists, etc.) has been internalized in the weights during SFT: 97\% of the training samples use only this instruction. The full written specification is about 2,700 tokens long and has never been used as a training input.

\textbf{Advantages of the short instruction:}

\begin{itemize}

\item \textbf{Low inference cost.} The input of a page consists of about 2,400--3,500 visual tokens and 3 text tokens. Attaching the full 2,700-token specification to every request would increase the prefill length by about 80--110\%; even a 241-token generic structured prompt adds about 7--10\%.
  
\item \textbf{Identical training and inference.} Apart from about 3\% of SFT samples that use a medium-length written specification, SFT, preference sampling, reinforcement learning, and deployment all use the same instruction, so there is no distribution shift between how the task is phrased in training and at inference; the on-policy samples of post-training also take exactly the deployment input form.
  
\item \textbf{Stable and reproducible output.} Different callers do not obtain different formats by rephrasing the prompt; with greedy decoding, the output for a given image is deterministic.
  
\item \textbf{Specification changes do not depend on prompt engineering.} When a convention changes (e.g., the block granularity of lists), it is updated through data and training, and callers' code need not change.

\end{itemize}

The trade-off is that the model does not accept free-form instructions (e.g., ``extract tables only''); such needs should be met by filtering the JSON downstream.

\section{Output Examples}\label{sec:C}

The following are raw outputs of Stockmark-OCR on the three benchmarks. 

\medskip\noindent\textbf{C.1\quad OmniDocBench-JASyn $\cdot$ Horizontal report}\par\nopagebreak

\begin{figure}[H]
\centering
\includegraphics[width=0.95\linewidth]{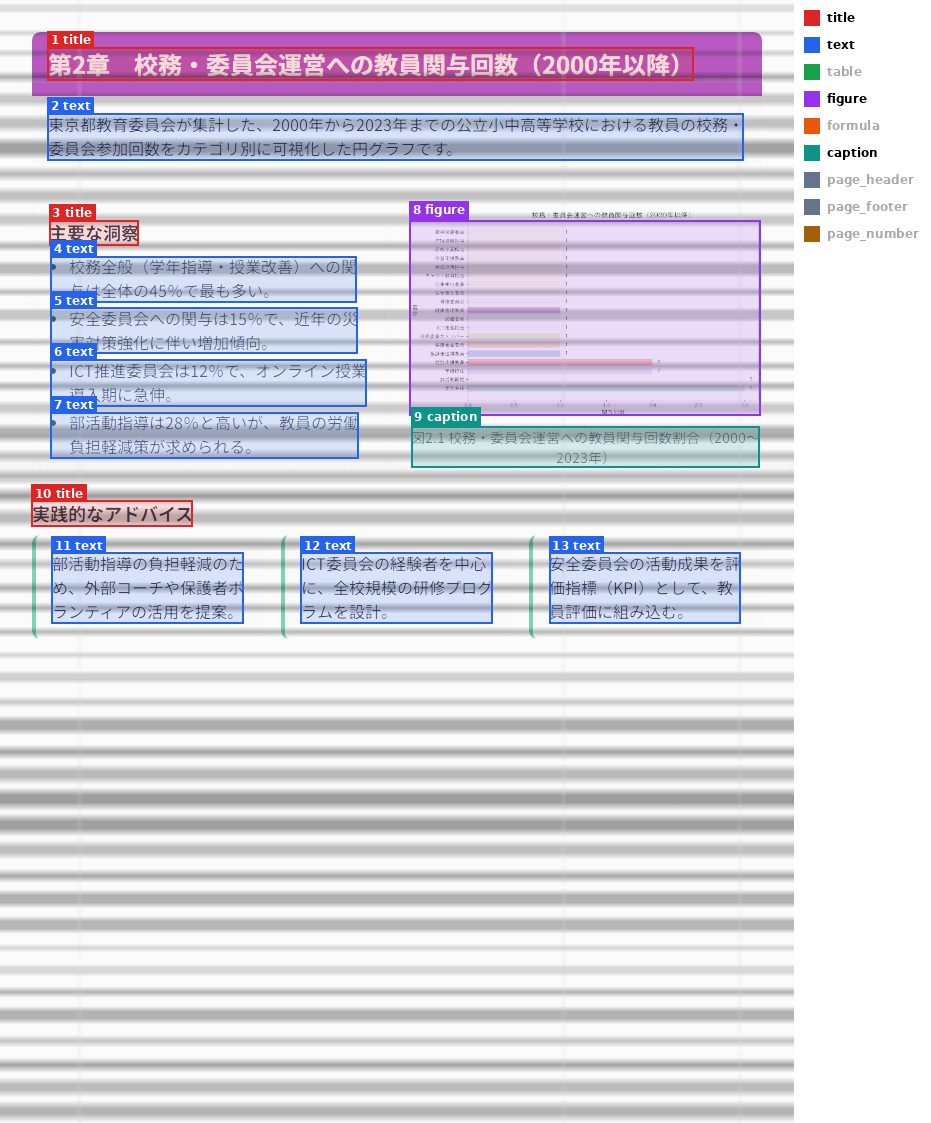}
\caption{bbox / class visualization}
\end{figure}

\begin{Shaded}
\begin{JSONHighlighting}
\{
  \KeyTok{"page"}: [
    \{\KeyTok{"class"}: \StringTok{"title"}, \KeyTok{"bbox"}: [\DecValTok{60}, \DecValTok{42}, \DecValTok{873}, \DecValTok{72}],
     \KeyTok{"contents"}: \StringTok{"第2章　校務・委員会運営への教員関与回数（2000年以降）"}, \KeyTok{"order"}: \DecValTok{1}\},
    \{\KeyTok{"class"}: \StringTok{"text"}, \KeyTok{"bbox"}: [\DecValTok{60}, \DecValTok{101}, \DecValTok{936}, \DecValTok{143}],
     \KeyTok{"contents"}: \StringTok{"東京都教育委員会が集計した、2000年から2023年までの公立小中高等学校における教員の校務・委員会参加回数をカテゴリ別に可視化した円グラフです。"}, \KeyTok{"order"}: \DecValTok{2}\},
    \{\KeyTok{"class"}: \StringTok{"title"}, \KeyTok{"bbox"}: [\DecValTok{62}, \DecValTok{196}, \DecValTok{175}, \DecValTok{219}],
     \KeyTok{"contents"}: \StringTok{"主要な洞察"}, \KeyTok{"order"}: \DecValTok{3}\},
    \{\KeyTok{"class"}: \StringTok{"text"}, \KeyTok{"bbox"}: [\DecValTok{64}, \DecValTok{228}, \DecValTok{449}, \DecValTok{269}],
     \KeyTok{"contents"}: \StringTok{"- 校務全般（学年指導・授業改善）への関与は全体の45％で最も多い。"}, \KeyTok{"order"}: \DecValTok{4}\},
    \{\KeyTok{"class"}: \StringTok{"text"}, \KeyTok{"bbox"}: [\DecValTok{64}, \DecValTok{274}, \DecValTok{450}, \DecValTok{315}],
     \KeyTok{"contents"}: \StringTok{"- 安全委員会への関与は15％で、近年の災害対策強化に伴い増加傾向。"}, \KeyTok{"order"}: \DecValTok{5}\},
    \{\KeyTok{"class"}: \StringTok{"text"}, \KeyTok{"bbox"}: [\DecValTok{64}, \DecValTok{320}, \DecValTok{462}, \DecValTok{362}],
     \KeyTok{"contents"}: \StringTok{"- ICT推進委員会は12％で、オンライン授業導入期に急伸。"}, \KeyTok{"order"}: \DecValTok{6}\},
    \{\KeyTok{"class"}: \StringTok{"text"}, \KeyTok{"bbox"}: [\DecValTok{64}, \DecValTok{367}, \DecValTok{452}, \DecValTok{408}],
     \KeyTok{"contents"}: \StringTok{"- 部活動指導は28％と高いが、教員の労働負担軽減策が求められる。"}, \KeyTok{"order"}: \DecValTok{7}\},
    \{\KeyTok{"class"}: \StringTok{"figure"}, \KeyTok{"bbox"}: [\DecValTok{516}, \DecValTok{196}, \DecValTok{958}, \DecValTok{370}],
     \KeyTok{"contents"}: \StringTok{""}, \KeyTok{"order"}: \DecValTok{8}\},
    \{\KeyTok{"class"}: \StringTok{"caption"}, \KeyTok{"bbox"}: [\DecValTok{518}, \DecValTok{380}, \DecValTok{957}, \DecValTok{416}],
     \KeyTok{"contents"}: \StringTok{"図2.1 校務・委員会運営への教員関与回数割合（2000～2023年）"}, \KeyTok{"order"}: \DecValTok{9}\},
    \{\KeyTok{"class"}: \StringTok{"title"}, \KeyTok{"bbox"}: [\DecValTok{40}, \DecValTok{446}, \DecValTok{243}, \DecValTok{469}],
     \KeyTok{"contents"}: \StringTok{"実践的なアドバイス"}, \KeyTok{"order"}: \DecValTok{10}\},
    \{\KeyTok{"class"}: \StringTok{"text"}, \KeyTok{"bbox"}: [\DecValTok{65}, \DecValTok{492}, \DecValTok{307}, \DecValTok{555}],
     \KeyTok{"contents"}: \StringTok{"部活動指導の負担軽減のため、外部コーチや保護者ボランティアの活用を提案。"}, \KeyTok{"order"}: \DecValTok{11}\},
    \{\KeyTok{"class"}: \StringTok{"text"}, \KeyTok{"bbox"}: [\DecValTok{379}, \DecValTok{492}, \DecValTok{620}, \DecValTok{555}],
     \KeyTok{"contents"}: \StringTok{"ICT委員会の経験者を中心に、全校規模の研修プログラムを設計。"}, \KeyTok{"order"}: \DecValTok{12}\},
    \{\KeyTok{"class"}: \StringTok{"text"}, \KeyTok{"bbox"}: [\DecValTok{692}, \DecValTok{492}, \DecValTok{933}, \DecValTok{555}],
     \KeyTok{"contents"}: \StringTok{"安全委員会の活動成果を評価指標（KPI）として、教員評価に組み込む。"}, \KeyTok{"order"}: \DecValTok{13}\}
  ]
\}
\end{JSONHighlighting}
\end{Shaded}

\medskip\noindent\textbf{C.2\quad OmniDocBench-JASyn $\cdot$ Academic paper}\par\nopagebreak

\begin{figure}[H]
\centering
\includegraphics[width=0.95\linewidth]{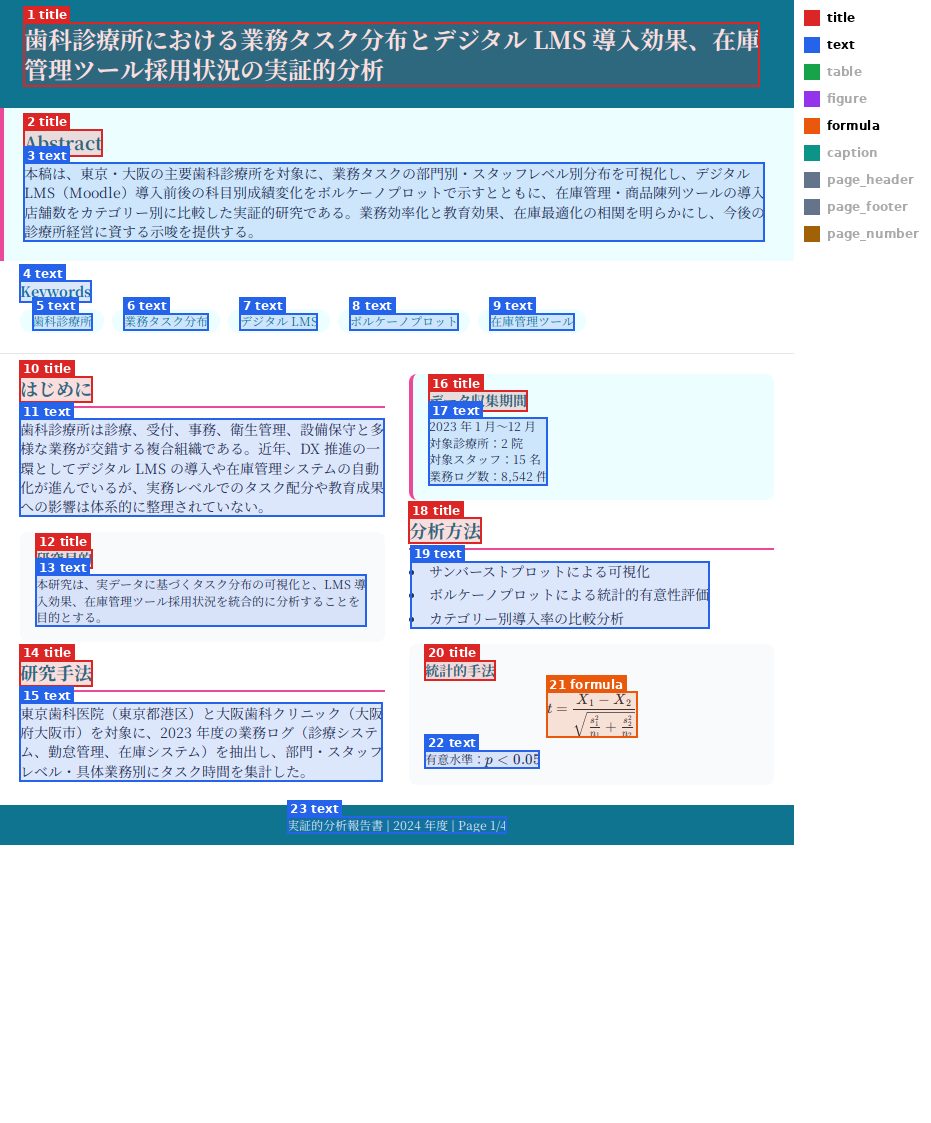}
\caption{bbox / class visualization}
\end{figure}

\begin{Shaded}
\begin{JSONHighlighting}
\{
  \KeyTok{"page"}: [
    \{\KeyTok{"class"}: \StringTok{"title"}, \KeyTok{"bbox"}: [\DecValTok{30}, \DecValTok{20}, \DecValTok{957}, \DecValTok{77}],
     \KeyTok{"contents"}: \StringTok{"歯科診療所における業務タスク分布とデジタル LMS 導入効果、在庫管理ツール採用状況の実証的分析"}, \KeyTok{"order"}: \DecValTok{1}\},
    \{\KeyTok{"class"}: \StringTok{"title"}, \KeyTok{"bbox"}: [\DecValTok{30}, \DecValTok{115}, \DecValTok{129}, \DecValTok{139}],
     \KeyTok{"contents"}: \StringTok{"Abstract"}, \KeyTok{"order"}: \DecValTok{2}\},
    \{\KeyTok{"class"}: \StringTok{"text"}, \KeyTok{"bbox"}: [\DecValTok{30}, \DecValTok{145}, \DecValTok{963}, \DecValTok{215}],
     \KeyTok{"contents"}: \StringTok{"本稿は、東京・大阪の主要歯科診療所を対象に、業務タスクの部門別・スタッフレベル別分布を可視化し、デジタル LMS（Moodle）導入前後の科目別成績変化をボルケーノプロットで示すとともに、在庫管理・商品陳列ツールの導入店舗数をカテゴリー別に比較した実証的研究である。業務効率化と教育効果、在庫最適化の相関を明らかにし、今後の診療所経営に資する示唆を提供する。"}, \KeyTok{"order"}: \DecValTok{3}\},
    \{\KeyTok{"class"}: \StringTok{"text"}, \KeyTok{"bbox"}: [\DecValTok{25}, \DecValTok{250}, \DecValTok{115}, \DecValTok{269}],
     \KeyTok{"contents"}: \StringTok{"Keywords"}, \KeyTok{"order"}: \DecValTok{4}\},
    \{\KeyTok{"class"}: \StringTok{"text"}, \KeyTok{"bbox"}: [\DecValTok{41}, \DecValTok{279}, \DecValTok{116}, \DecValTok{294}],
     \KeyTok{"contents"}: \StringTok{"歯科診療所"}, \KeyTok{"order"}: \DecValTok{5}\},
    \{\KeyTok{"class"}: \StringTok{"text"}, \KeyTok{"bbox"}: [\DecValTok{156}, \DecValTok{279}, \DecValTok{262}, \DecValTok{294}],
     \KeyTok{"contents"}: \StringTok{"業務タスク分布"}, \KeyTok{"order"}: \DecValTok{6}\},
    \{\KeyTok{"class"}: \StringTok{"text"}, \KeyTok{"bbox"}: [\DecValTok{302}, \DecValTok{279}, \DecValTok{400}, \DecValTok{294}],
     \KeyTok{"contents"}: \StringTok{"デジタル LMS"}, \KeyTok{"order"}: \DecValTok{7}\},
    \{\KeyTok{"class"}: \StringTok{"text"}, \KeyTok{"bbox"}: [\DecValTok{440}, \DecValTok{279}, \DecValTok{577}, \DecValTok{294}],
     \KeyTok{"contents"}: \StringTok{"ボルケーノプロット"}, \KeyTok{"order"}: \DecValTok{8}\},
    \{\KeyTok{"class"}: \StringTok{"text"}, \KeyTok{"bbox"}: [\DecValTok{617}, \DecValTok{279}, \DecValTok{723}, \DecValTok{294}],
     \KeyTok{"contents"}: \StringTok{"在庫管理ツール"}, \KeyTok{"order"}: \DecValTok{9}\},
    \{\KeyTok{"class"}: \StringTok{"title"}, \KeyTok{"bbox"}: [\DecValTok{25}, \DecValTok{335}, \DecValTok{116}, \DecValTok{358}],
     \KeyTok{"contents"}: \StringTok{"はじめに"}, \KeyTok{"order"}: \DecValTok{10}\},
    \{\KeyTok{"class"}: \StringTok{"text"}, \KeyTok{"bbox"}: [\DecValTok{25}, \DecValTok{373}, \DecValTok{484}, \DecValTok{460}],
     \KeyTok{"contents"}: \StringTok{"歯科診療所は診療、受付、事務、衛生管理、設備保守と多様な業務が交錯する複合組織である。近年、DX 推進の一環としてデジタル LMS の導入や在庫管理システムの自動化が進んでいるが、実務レベルでのタスク配分や教育成果への影響は体系的に整理されていない。"}, \KeyTok{"order"}: \DecValTok{11}\},
    \{\KeyTok{"class"}: \StringTok{"title"}, \KeyTok{"bbox"}: [\DecValTok{45}, \DecValTok{489}, \DecValTok{116}, \DecValTok{506}],
     \KeyTok{"contents"}: \StringTok{"研究目的"}, \KeyTok{"order"}: \DecValTok{12}\},
    \{\KeyTok{"class"}: \StringTok{"text"}, \KeyTok{"bbox"}: [\DecValTok{45}, \DecValTok{512}, \DecValTok{461}, \DecValTok{558}],
     \KeyTok{"contents"}: \StringTok{"本研究は、実データに基づくタスク分布の可視化と、LMS 導入効果、在庫管理ツール採用状況を統合的に分析することを目的とする。"}, \KeyTok{"order"}: \DecValTok{13}\},
    \{\KeyTok{"class"}: \StringTok{"title"}, \KeyTok{"bbox"}: [\DecValTok{25}, \DecValTok{588}, \DecValTok{116}, \DecValTok{611}],
     \KeyTok{"contents"}: \StringTok{"研究手法"}, \KeyTok{"order"}: \DecValTok{14}\},
    \{\KeyTok{"class"}: \StringTok{"text"}, \KeyTok{"bbox"}: [\DecValTok{25}, \DecValTok{626}, \DecValTok{482}, \DecValTok{696}],
     \KeyTok{"contents"}: \StringTok{"東京歯科医院（東京都港区）と大阪歯科クリニック（大阪府大阪市）を対象に、2023 年度の業務ログ（診療システム、勤怠管理、在庫システム）を抽出し、部門・スタッフレベル・具体業務別にタスク時間を集計した。"}, \KeyTok{"order"}: \DecValTok{15}\},
    \{\KeyTok{"class"}: \StringTok{"title"}, \KeyTok{"bbox"}: [\DecValTok{540}, \DecValTok{348}, \DecValTok{664}, \DecValTok{366}],
     \KeyTok{"contents"}: \StringTok{"データ収集期間"}, \KeyTok{"order"}: \DecValTok{16}\},
    \{\KeyTok{"class"}: \StringTok{"text"}, \KeyTok{"bbox"}: [\DecValTok{540}, \DecValTok{372}, \DecValTok{690}, \DecValTok{432}],
     \KeyTok{"contents"}: \StringTok{"2023 年 1 月～12 月\textbackslash{}n対象診療所：2 院\textbackslash{}n対象スタッフ：15 名\textbackslash{}n業務ログ数：8,542 件"}, \KeyTok{"order"}: \DecValTok{17}\},
    \{\KeyTok{"class"}: \StringTok{"title"}, \KeyTok{"bbox"}: [\DecValTok{515}, \DecValTok{461}, \DecValTok{606}, \DecValTok{484}],
     \KeyTok{"contents"}: \StringTok{"分析方法"}, \KeyTok{"order"}: \DecValTok{18}\},
    \{\KeyTok{"class"}: \StringTok{"text"}, \KeyTok{"bbox"}: [\DecValTok{517}, \DecValTok{500}, \DecValTok{893}, \DecValTok{560}],
     \KeyTok{"contents"}: \StringTok{"- サンバーストプロットによる可視化\textbackslash{}n- ボルケーノプロットによる統計的有意性評価\textbackslash{}n- カテゴリー別導入率の比較分析"}, \KeyTok{"order"}: \DecValTok{19}\},
    \{\KeyTok{"class"}: \StringTok{"title"}, \KeyTok{"bbox"}: [\DecValTok{535}, \DecValTok{588}, \DecValTok{624}, \DecValTok{606}],
     \KeyTok{"contents"}: \StringTok{"統計的手法"}, \KeyTok{"order"}: \DecValTok{20}\},
    \{\KeyTok{"class"}: \StringTok{"formula"}, \KeyTok{"bbox"}: [\DecValTok{688}, \DecValTok{616}, \DecValTok{803}, \DecValTok{657}],
     \KeyTok{"contents"}: \StringTok{"t = \textbackslash{}\textbackslash{}frac\{\textbackslash{}\textbackslash{}bar\{X\}_1 - \textbackslash{}\textbackslash{}bar\{X\}_2\}\{\textbackslash{}\textbackslash{}sqrt\{\textbackslash{}\textbackslash{}frac\{s_1^2\}\{n_1\} + \textbackslash{}\textbackslash{}frac\{s_2^2\}\{n_2\}\}\}"}, \KeyTok{"order"}: \DecValTok{21}\},
    \{\KeyTok{"class"}: \StringTok{"text"}, \KeyTok{"bbox"}: [\DecValTok{535}, \DecValTok{668}, \DecValTok{680}, \DecValTok{684}],
     \KeyTok{"contents"}: \StringTok{"有意水準：\textbackslash{}\textbackslash{}(p < 0.05\textbackslash{}\textbackslash{})"}, \KeyTok{"order"}: \DecValTok{22}\},
    \{\KeyTok{"class"}: \StringTok{"text"}, \KeyTok{"bbox"}: [\DecValTok{362}, \DecValTok{727}, \DecValTok{638}, \DecValTok{742}],
     \KeyTok{"contents"}: \StringTok{"実証的分析報告書 | 2024 年度 | Page 1/4"}, \KeyTok{"order"}: \DecValTok{23}\}
  ]
\}
\end{JSONHighlighting}
\end{Shaded}

\medskip\noindent\textbf{C.3\quad OmniDocBench-JASyn $\cdot$ Exam paper}\par\nopagebreak

\begin{figure}[H]
\centering
\includegraphics[width=0.95\linewidth]{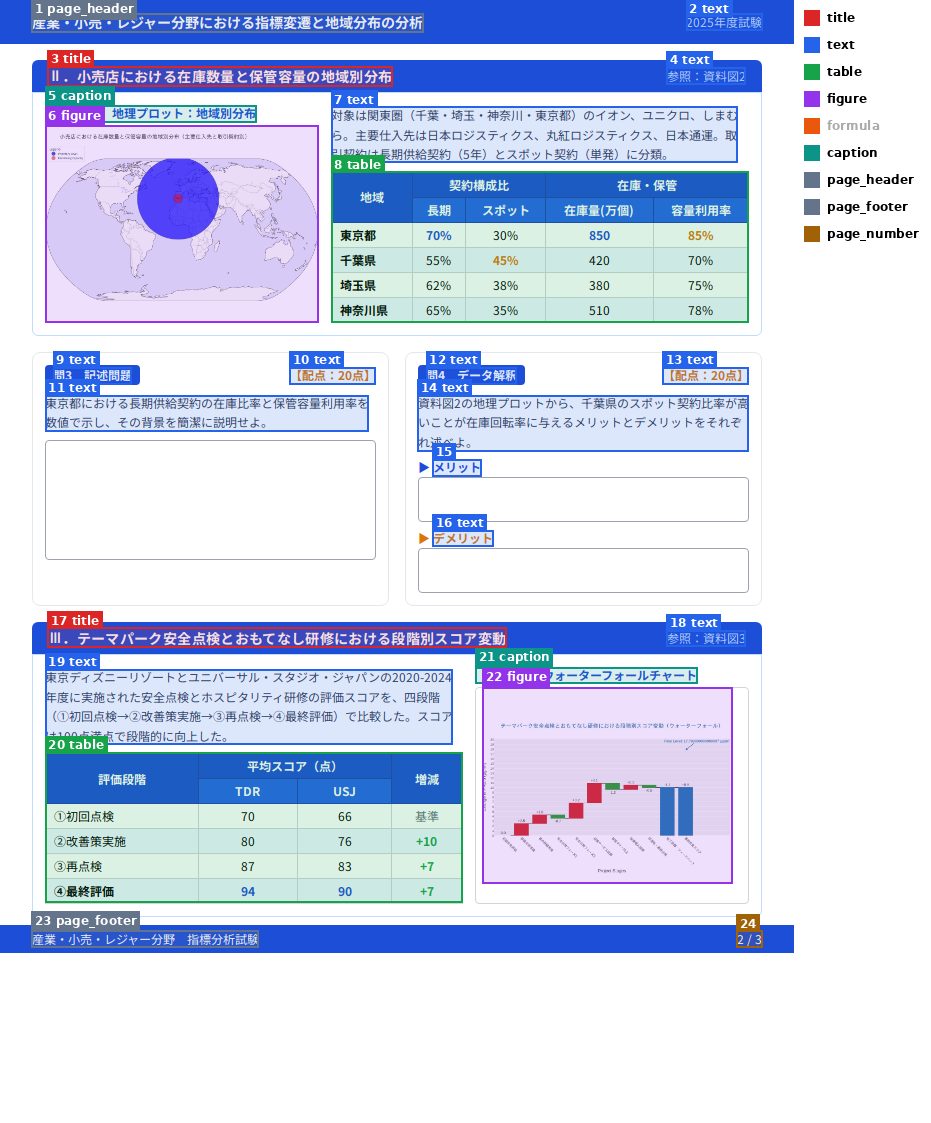}
\caption{bbox / class visualization}
\end{figure}

\begin{Shaded}
\begin{JSONHighlighting}
\{
  \KeyTok{"page"}: [
    \{\KeyTok{"class"}: \StringTok{"page_header"}, \KeyTok{"bbox"}: [\DecValTok{40}, \DecValTok{12}, \DecValTok{533}, \DecValTok{29}],
     \KeyTok{"contents"}: \StringTok{"産業・小売・レジャー分野における指標変遷と地域分布の分析"}, \KeyTok{"order"}: \DecValTok{1}\},
    \{\KeyTok{"class"}: \StringTok{"text"}, \KeyTok{"bbox"}: [\DecValTok{864}, \DecValTok{12}, \DecValTok{960}, \DecValTok{27}],
     \KeyTok{"contents"}: \StringTok{"2025年度試験"}, \KeyTok{"order"}: \DecValTok{2}\},
    \{\KeyTok{"class"}: \StringTok{"title"}, \KeyTok{"bbox"}: [\DecValTok{60}, \DecValTok{59}, \DecValTok{494}, \DecValTok{77}],
     \KeyTok{"contents"}: \StringTok{"Ⅱ．小売店における在庫数量と保管容量の地域別分布"}, \KeyTok{"order"}: \DecValTok{3}\},
    \{\KeyTok{"class"}: \StringTok{"text"}, \KeyTok{"bbox"}: [\DecValTok{840}, \DecValTok{60}, \DecValTok{939}, \DecValTok{75}],
     \KeyTok{"contents"}: \StringTok{"参照：資料図2"}, \KeyTok{"order"}: \DecValTok{4}\},
    \{\KeyTok{"class"}: \StringTok{"caption"}, \KeyTok{"bbox"}: [\DecValTok{57}, \DecValTok{94}, \DecValTok{323}, \DecValTok{109}],
     \KeyTok{"contents"}: \StringTok{"【資料図2】地理プロット：地域別分布"}, \KeyTok{"order"}: \DecValTok{5}\},
    \{\KeyTok{"class"}: \StringTok{"figure"}, \KeyTok{"bbox"}: [\DecValTok{57}, \DecValTok{112}, \DecValTok{401}, \DecValTok{287}],
     \KeyTok{"contents"}: \StringTok{""}, \KeyTok{"order"}: \DecValTok{6}\},
    \{\KeyTok{"class"}: \StringTok{"text"}, \KeyTok{"bbox"}: [\DecValTok{417}, \DecValTok{95}, \DecValTok{929}, \DecValTok{145}],
     \KeyTok{"contents"}: \StringTok{"対象は関東圏（千葉・埼玉・神奈川・東京都）のイオン、ユニクロ、しまむら。主要仕入先は日本ロジスティクス、丸紅ロジスティクス、日本通運。取引契約は長期供給契約（5年）とスポット契約（単発）に分類。"}, \KeyTok{"order"}: \DecValTok{7}\},
    \{\KeyTok{"class"}: \StringTok{"table"}, \KeyTok{"bbox"}: [\DecValTok{417}, \DecValTok{153}, \DecValTok{943}, \DecValTok{287}],
     \KeyTok{"contents"}: \StringTok{"<table><tr><th rowspan=\textbackslash{}"2\textbackslash{}">地域</th><th colspan=\textbackslash{}"2\textbackslash{}">契約構成比</th><th colspan=\textbackslash{}"2\textbackslash{}">在庫・保管</th></tr><tr><th>長期</th><th>スポット</th><th>在庫量(万個)</th><th>容量利用率</th></tr><tr><td>東京都</td><td>70
    \{\KeyTok{"class"}: \StringTok{"text"}, \KeyTok{"bbox"}: [\DecValTok{67}, \DecValTok{327}, \DecValTok{166}, \DecValTok{342}],
     \KeyTok{"contents"}: \StringTok{"問3　記述問題"}, \KeyTok{"order"}: \DecValTok{9}\},
    \{\KeyTok{"class"}: \StringTok{"text"}, \KeyTok{"bbox"}: [\DecValTok{365}, \DecValTok{327}, \DecValTok{473}, \DecValTok{342}],
     \KeyTok{"contents"}: \StringTok{"【配点：20点】"}, \KeyTok{"order"}: \DecValTok{10}\},
    \{\KeyTok{"class"}: \StringTok{"text"}, \KeyTok{"bbox"}: [\DecValTok{57}, \DecValTok{352}, \DecValTok{464}, \DecValTok{384}],
     \KeyTok{"contents"}: \StringTok{"東京都における長期供給契約の在庫比率と保管容量利用率を数値で示し、その背景を簡潔に説明せよ。"}, \KeyTok{"order"}: \DecValTok{11}\},
    \{\KeyTok{"class"}: \StringTok{"text"}, \KeyTok{"bbox"}: [\DecValTok{537}, \DecValTok{327}, \DecValTok{651}, \DecValTok{342}],
     \KeyTok{"contents"}: \StringTok{"問4　データ解釈"}, \KeyTok{"order"}: \DecValTok{12}\},
    \{\KeyTok{"class"}: \StringTok{"text"}, \KeyTok{"bbox"}: [\DecValTok{835}, \DecValTok{327}, \DecValTok{943}, \DecValTok{342}],
     \KeyTok{"contents"}: \StringTok{"【配点：20点】"}, \KeyTok{"order"}: \DecValTok{13}\},
    \{\KeyTok{"class"}: \StringTok{"text"}, \KeyTok{"bbox"}: [\DecValTok{526}, \DecValTok{352}, \DecValTok{943}, \DecValTok{402}],
     \KeyTok{"contents"}: \StringTok{"資料図2の地理プロットから、千葉県のスポット契約比率が高いことが在庫回転率に与えるメリットとデメリットをそれぞれ述べよ。"}, \KeyTok{"order"}: \DecValTok{14}\},
    \{\KeyTok{"class"}: \StringTok{"text"}, \KeyTok{"bbox"}: [\DecValTok{545}, \DecValTok{409}, \DecValTok{606}, \DecValTok{424}],
     \KeyTok{"contents"}: \StringTok{"メリット"}, \KeyTok{"order"}: \DecValTok{15}\},
    \{\KeyTok{"class"}: \StringTok{"text"}, \KeyTok{"bbox"}: [\DecValTok{545}, \DecValTok{472}, \DecValTok{621}, \DecValTok{487}],
     \KeyTok{"contents"}: \StringTok{"デメリット"}, \KeyTok{"order"}: \DecValTok{16}\},
    \{\KeyTok{"class"}: \StringTok{"title"}, \KeyTok{"bbox"}: [\DecValTok{60}, \DecValTok{559}, \DecValTok{638}, \DecValTok{577}],
     \KeyTok{"contents"}: \StringTok{"Ⅲ．テーマパーク安全点検とおもてなし研修における段階別スコア変動"}, \KeyTok{"order"}: \DecValTok{17}\},
    \{\KeyTok{"class"}: \StringTok{"text"}, \KeyTok{"bbox"}: [\DecValTok{840}, \DecValTok{561}, \DecValTok{939}, \DecValTok{576}],
     \KeyTok{"contents"}: \StringTok{"参照：資料図3"}, \KeyTok{"order"}: \DecValTok{18}\},
    \{\KeyTok{"class"}: \StringTok{"text"}, \KeyTok{"bbox"}: [\DecValTok{57}, \DecValTok{596}, \DecValTok{570}, \DecValTok{663}],
     \KeyTok{"contents"}: \StringTok{"東京ディズニーリゾートとユニバーサル・スタジオ・ジャパンの2020-2024年度に実施された安全点検とホスピタリティ研修の評価スコアを、四段階（①初回点検→②改善策実施→③再点検→④最終評価）で比較した。スコアは100点満点で段階的に向上した。"}, \KeyTok{"order"}: \DecValTok{19}\},
    \{\KeyTok{"class"}: \StringTok{"table"}, \KeyTok{"bbox"}: [\DecValTok{57}, \DecValTok{670}, \DecValTok{583}, \DecValTok{804}],
     \KeyTok{"contents"}: \StringTok{"<table><tr><th rowspan=\textbackslash{}"2\textbackslash{}">評価段階</th><th colspan=\textbackslash{}"2\textbackslash{}">平均スコア（点）</th><th rowspan=\textbackslash{}"2\textbackslash{}">増減</th></tr><tr><th>TDR</th><th>USJ</th></tr><tr><td>①初回点検</td><td>70</td><td>66</td><td>基準</td></tr><tr><td>②改善策実施</td><td>80</td><td>76</td><td>+10</td></tr><tr><td>③再点検</td><td>87</td><td>83</td><td>+7</td></tr><tr><td>④最終評価</td><td>94</td><td>90</td><td>+7</td></tr></table>"}, \KeyTok{"order"}: \DecValTok{20}\},
    \{\KeyTok{"class"}: \StringTok{"caption"}, \KeyTok{"bbox"}: [\DecValTok{599}, \DecValTok{594}, \DecValTok{878}, \DecValTok{609}],
     \KeyTok{"contents"}: \StringTok{"【資料図3】ウォーターフォールチャート"}, \KeyTok{"order"}: \DecValTok{21}\},
    \{\KeyTok{"class"}: \StringTok{"figure"}, \KeyTok{"bbox"}: [\DecValTok{608}, \DecValTok{612}, \DecValTok{922}, \DecValTok{787}],
     \KeyTok{"contents"}: \StringTok{""}, \KeyTok{"order"}: \DecValTok{22}\},
    \{\KeyTok{"class"}: \StringTok{"page_footer"}, \KeyTok{"bbox"}: [\DecValTok{40}, \DecValTok{829}, \DecValTok{326}, \DecValTok{844}],
     \KeyTok{"contents"}: \StringTok{"産業・小売・レジャー分野　指標分析試験"}, \KeyTok{"order"}: \DecValTok{23}\},
    \{\KeyTok{"class"}: \StringTok{"page_number"}, \KeyTok{"bbox"}: [\DecValTok{928}, \DecValTok{829}, \DecValTok{960}, \DecValTok{844}],
     \KeyTok{"contents"}: \StringTok{"2 / 3"}, \KeyTok{"order"}: \DecValTok{24}\}
  ]
\}
\end{JSONHighlighting}
\end{Shaded}

\medskip\noindent\textbf{C.4\quad VJRODa $\cdot$ Vertical assembly report}\par\nopagebreak

\begin{figure}[H]
\centering
\includegraphics[width=0.95\linewidth]{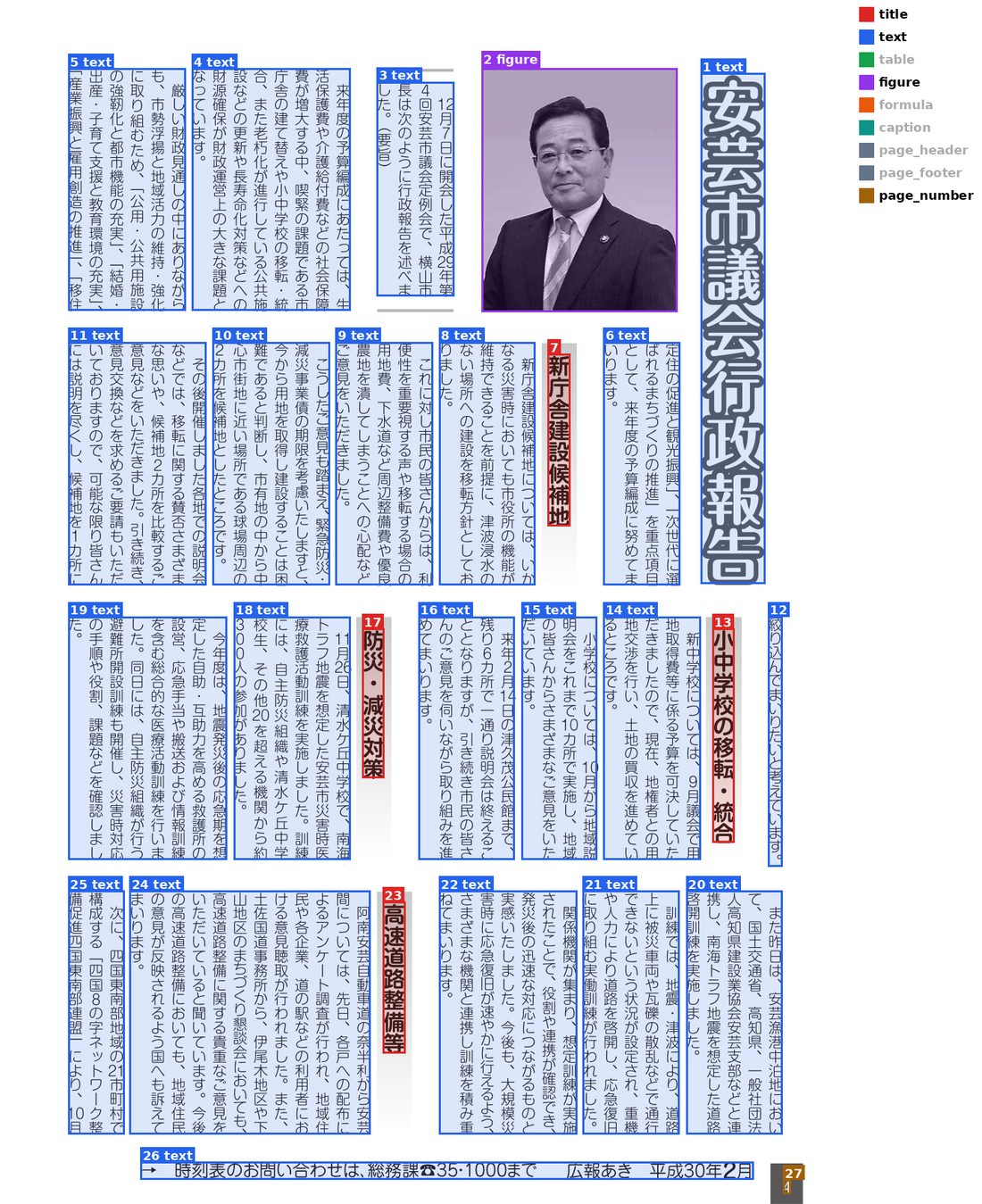}
\caption{bbox / class visualization}
\end{figure}

\begin{Shaded}
\begin{JSONHighlighting}
\{
  \KeyTok{"page"}: [
    \{\KeyTok{"class"}: \StringTok{"text"}, \KeyTok{"bbox"}: [\DecValTok{822}, \DecValTok{61}, \DecValTok{898}, \DecValTok{485}],
     \KeyTok{"contents"}: \StringTok{"安芸市議会行政報告"}, \KeyTok{"order"}: \DecValTok{1}\},
    \{\KeyTok{"class"}: \StringTok{"figure"}, \KeyTok{"bbox"}: [\DecValTok{565}, \DecValTok{57}, \DecValTok{795}, \DecValTok{259}],
     \KeyTok{"contents"}: \StringTok{""}, \KeyTok{"order"}: \DecValTok{2}\},
    \{\KeyTok{"class"}: \StringTok{"text"}, \KeyTok{"bbox"}: [\DecValTok{442}, \DecValTok{68}, \DecValTok{533}, \DecValTok{246}],
     \KeyTok{"contents"}: \StringTok{"12月７日に開会した平成29年第４回安芸市議会定例会で、横山市長は次のように行政報告を述べました。（要旨）"}, \KeyTok{"order"}: \DecValTok{3}\},
    \{\KeyTok{"class"}: \StringTok{"text"}, \KeyTok{"bbox"}: [\DecValTok{225}, \DecValTok{57}, \DecValTok{411}, \DecValTok{258}],
     \KeyTok{"contents"}: \StringTok{"来年度の予算編成にあたっては、生活保護費や介護給付費などの社会保障費が増大する中、喫緊の課題である市庁舎の建て替えや小中学校の移転・統合、また老朽化が進行している公共施設などの更新や長寿命化対策などへの財源確保が財政運営上の大きな課題となっています。"}, \KeyTok{"order"}: \DecValTok{4}\},
    \{\KeyTok{"class"}: \StringTok{"text"}, \KeyTok{"bbox"}: [\DecValTok{80}, \DecValTok{57}, \DecValTok{218}, \DecValTok{258}],
     \KeyTok{"contents"}: \StringTok{"厳しい財政見通しの中にありながらも、市勢浮揚と地域活力の維持・強化に取り組むため、「公用・公共用施設の強靭化と都市機能の充実」、「結婚・出産・子育て支援と教育環境の充実」、「産業振興と雇用創造の推進」、「移住"}, \KeyTok{"order"}: \DecValTok{5}\},
    \{\KeyTok{"class"}: \StringTok{"text"}, \KeyTok{"bbox"}: [\DecValTok{708}, \DecValTok{284}, \DecValTok{798}, \DecValTok{486}],
     \KeyTok{"contents"}: \StringTok{"定住の促進と観光振興」、「次世代に選ばれるまちづくりの推進」を重点項目として、来年度の予算編成に努めてまいります。"}, \KeyTok{"order"}: \DecValTok{6}\},
    \{\KeyTok{"class"}: \StringTok{"title"}, \KeyTok{"bbox"}: [\DecValTok{643}, \DecValTok{294}, \DecValTok{669}, \DecValTok{437}],
     \KeyTok{"contents"}: \StringTok{"新庁舎建設候補地"}, \KeyTok{"order"}: \DecValTok{7}\},
    \{\KeyTok{"class"}: \StringTok{"text"}, \KeyTok{"bbox"}: [\DecValTok{515}, \DecValTok{284}, \DecValTok{628}, \DecValTok{486}],
     \KeyTok{"contents"}: \StringTok{"新庁舎建設候補地については、いかなる災害時においても市役所の機能が維持できることを前提に、津波浸水のない場所への建設を移転方針としておりました。"}, \KeyTok{"order"}: \DecValTok{8}\},
    \{\KeyTok{"class"}: \StringTok{"text"}, \KeyTok{"bbox"}: [\DecValTok{394}, \DecValTok{284}, \DecValTok{508}, \DecValTok{486}],
     \KeyTok{"contents"}: \StringTok{"これに対し市民の皆さんからは、利便性を重要視する声や移転する場合の用地費、下水道など周辺整備費や優良農地を潰してしまうことへの心配などご意見をいただきました。"}, \KeyTok{"order"}: \DecValTok{9}\},
    \{\KeyTok{"class"}: \StringTok{"text"}, \KeyTok{"bbox"}: [\DecValTok{249}, \DecValTok{284}, \DecValTok{387}, \DecValTok{486}],
     \KeyTok{"contents"}: \StringTok{"こうしたご意見も踏まえ、緊急防災・減災事業債の期限を考慮いたしますと、今から用地を取得し建設することは困難であると判断し、市有地の中から中心市街地に近い場所である球場周辺の２カ所を候補地としたところです。"}, \KeyTok{"order"}: \DecValTok{10}\},
    \{\KeyTok{"class"}: \StringTok{"text"}, \KeyTok{"bbox"}: [\DecValTok{80}, \DecValTok{284}, \DecValTok{242}, \DecValTok{486}],
     \KeyTok{"contents"}: \StringTok{"その後開催しました各地での説明会などでは、移転に関する賛否さまざまな思いや、候補地２カ所を比較するご意見などをいただきました。引き続き、意見交換などを求めるご要請もいただいておりますので、可能な限り皆さんには説明を尽くし、候補地を１カ所に"}, \KeyTok{"order"}: \DecValTok{11}\},
    \{\KeyTok{"class"}: \StringTok{"text"}, \KeyTok{"bbox"}: [\DecValTok{901}, \DecValTok{512}, \DecValTok{918}, \DecValTok{720}],
     \KeyTok{"contents"}: \StringTok{"絞り込んでまいりたいと考えています。"}, \KeyTok{"order"}: \DecValTok{12}\},
    \{\KeyTok{"class"}: \StringTok{"title"}, \KeyTok{"bbox"}: [\DecValTok{836}, \DecValTok{522}, \DecValTok{862}, \DecValTok{700}],
     \KeyTok{"contents"}: \StringTok{"小中学校の移転・統合"}, \KeyTok{"order"}: \DecValTok{13}\},
    \{\KeyTok{"class"}: \StringTok{"text"}, \KeyTok{"bbox"}: [\DecValTok{708}, \DecValTok{512}, \DecValTok{822}, \DecValTok{714}],
     \KeyTok{"contents"}: \StringTok{"新中学校については、９月議会で用地取得費等に係る予算を可決していただきましたので、現在、地権者との用地交渉を行い、土地の買収を進めているところです。"}, \KeyTok{"order"}: \DecValTok{14}\},
    \{\KeyTok{"class"}: \StringTok{"text"}, \KeyTok{"bbox"}: [\DecValTok{612}, \DecValTok{512}, \DecValTok{701}, \DecValTok{714}],
     \KeyTok{"contents"}: \StringTok{"小学校については、10月から地域説明会をこれまで10カ所で実施し、地域の皆さんからさまざまなご意見をいただいています。"}, \KeyTok{"order"}: \DecValTok{15}\},
    \{\KeyTok{"class"}: \StringTok{"text"}, \KeyTok{"bbox"}: [\DecValTok{491}, \DecValTok{512}, \DecValTok{604}, \DecValTok{714}],
     \KeyTok{"contents"}: \StringTok{"来年２月14日の津久茂公民館まで、残り６カ所で一通り説明会は終えることとなりますが、引き続き市民の皆さんのご意見を伺いながら取り組みを進めてまいります。"}, \KeyTok{"order"}: \DecValTok{16}\},
    \{\KeyTok{"class"}: \StringTok{"title"}, \KeyTok{"bbox"}: [\DecValTok{425}, \DecValTok{522}, \DecValTok{451}, \DecValTok{646}],
     \KeyTok{"contents"}: \StringTok{"防災・減災対策"}, \KeyTok{"order"}: \DecValTok{17}\},
    \{\KeyTok{"class"}: \StringTok{"text"}, \KeyTok{"bbox"}: [\DecValTok{274}, \DecValTok{512}, \DecValTok{411}, \DecValTok{714}],
     \KeyTok{"contents"}: \StringTok{"11月26日、清水ケ丘中学校で、南海トラフ地震を想定した安芸市災害時医療救護活動訓練を実施しました。訓練には、自主防災組織や清水ケ丘中学校生、その他20を超える機関から約３００人の参加がありました。"}, \KeyTok{"order"}: \DecValTok{18}\},
    \{\KeyTok{"class"}: \StringTok{"text"}, \KeyTok{"bbox"}: [\DecValTok{80}, \DecValTok{512}, \DecValTok{266}, \DecValTok{714}],
     \KeyTok{"contents"}: \StringTok{"今年度は、地震発災後の応急期を想定した自助・互助力を高める救護所の設営、応急手当や搬送および情報訓練を含む総合的な医療活動訓練を行いました。同日には、自主防災組織が行う避難所開設訓練も開催し、災害時対応の手順や役割、課題などを確認しました。"}, \KeyTok{"order"}: \DecValTok{19}\},
    \{\KeyTok{"class"}: \StringTok{"text"}, \KeyTok{"bbox"}: [\DecValTok{805}, \DecValTok{740}, \DecValTok{918}, \DecValTok{942}],
     \KeyTok{"contents"}: \StringTok{"また昨日は、安芸漁港中泊地において、国土交通省、高知県、一般社団法人高知県建設業協会安芸支部などと連携し、南海トラフ地震を想定した道路啓開訓練を実施しました。"}, \KeyTok{"order"}: \DecValTok{20}\},
    \{\KeyTok{"class"}: \StringTok{"text"}, \KeyTok{"bbox"}: [\DecValTok{684}, \DecValTok{740}, \DecValTok{797}, \DecValTok{942}],
     \KeyTok{"contents"}: \StringTok{"訓練では、地震・津波により、道路上に被災車両や瓦礫の散乱などで通行できないという状況が設定され、重機や人力により道路を啓開し、応急復旧に取り組む実働訓練が行われました。"}, \KeyTok{"order"}: \DecValTok{21}\},
    \{\KeyTok{"class"}: \StringTok{"text"}, \KeyTok{"bbox"}: [\DecValTok{515}, \DecValTok{740}, \DecValTok{677}, \DecValTok{942}],
     \KeyTok{"contents"}: \StringTok{"関係機関が集まり、想定訓練が実施されたことで、役割や連携が確認でき、発災後の迅速な対応につながるものと実感いたしました。今後も、大規模災害時に応急復旧が速やかに行えるよう、さまざまな機関と連携し訓練を積み重ねてまいります。"}, \KeyTok{"order"}: \DecValTok{22}\},
    \{\KeyTok{"class"}: \StringTok{"title"}, \KeyTok{"bbox"}: [\DecValTok{449}, \DecValTok{749}, \DecValTok{476}, \DecValTok{875}],
     \KeyTok{"contents"}: \StringTok{"高速道路整備等"}, \KeyTok{"order"}: \DecValTok{23}\},
    \{\KeyTok{"class"}: \StringTok{"text"}, \KeyTok{"bbox"}: [\DecValTok{152}, \DecValTok{740}, \DecValTok{435}, \DecValTok{942}],
     \KeyTok{"contents"}: \StringTok{"阿南安芸自動車道の奈半利から安芸間については、先日、各戸への配布によるアンケート調査が行われ、地域住民や各企業、道の駅などの利用者における意見聴取が行われました。また、土佐国道事務所から、伊尾木地区や下山地区のまちづくり懇談会においても、高速道路整備に関する貴重なご意見をいただいていると聞いています。今後の高速道路整備においても、地域住民の意見が反映されるよう国へも訴えてまいります。"}, \KeyTok{"order"}: \DecValTok{24}\},
    \{\KeyTok{"class"}: \StringTok{"text"}, \KeyTok{"bbox"}: [\DecValTok{80}, \DecValTok{740}, \DecValTok{146}, \DecValTok{942}],
     \KeyTok{"contents"}: \StringTok{"次に、四国東南部地域の21市町村で構成する「四国８の字ネットワーク整備促進四国東南部連盟」により、10月"}, \KeyTok{"order"}: \DecValTok{25}\},
    \{\KeyTok{"class"}: \StringTok{"text"}, \KeyTok{"bbox"}: [\DecValTok{165}, \DecValTok{965}, \DecValTok{884}, \DecValTok{980}],
     \KeyTok{"contents"}: \StringTok{"時刻表のお問い合わせは､総務課☎35･1000まで 広報あき　平成30年2月"}, \KeyTok{"order"}: \DecValTok{26}\},
    \{\KeyTok{"class"}: \StringTok{"page_number"}, \KeyTok{"bbox"}: [\DecValTok{919}, \DecValTok{980}, \DecValTok{928}, \DecValTok{992}],
     \KeyTok{"contents"}: \StringTok{"4"}, \KeyTok{"order"}: \DecValTok{27}\}
  ]
\}
\end{JSONHighlighting}
\end{Shaded}

\medskip\noindent\textbf{C.5\quad VJRODa $\cdot$ Vertical paper abstract}\par\nopagebreak

\begin{figure}[H]
\centering
\includegraphics[width=0.95\linewidth]{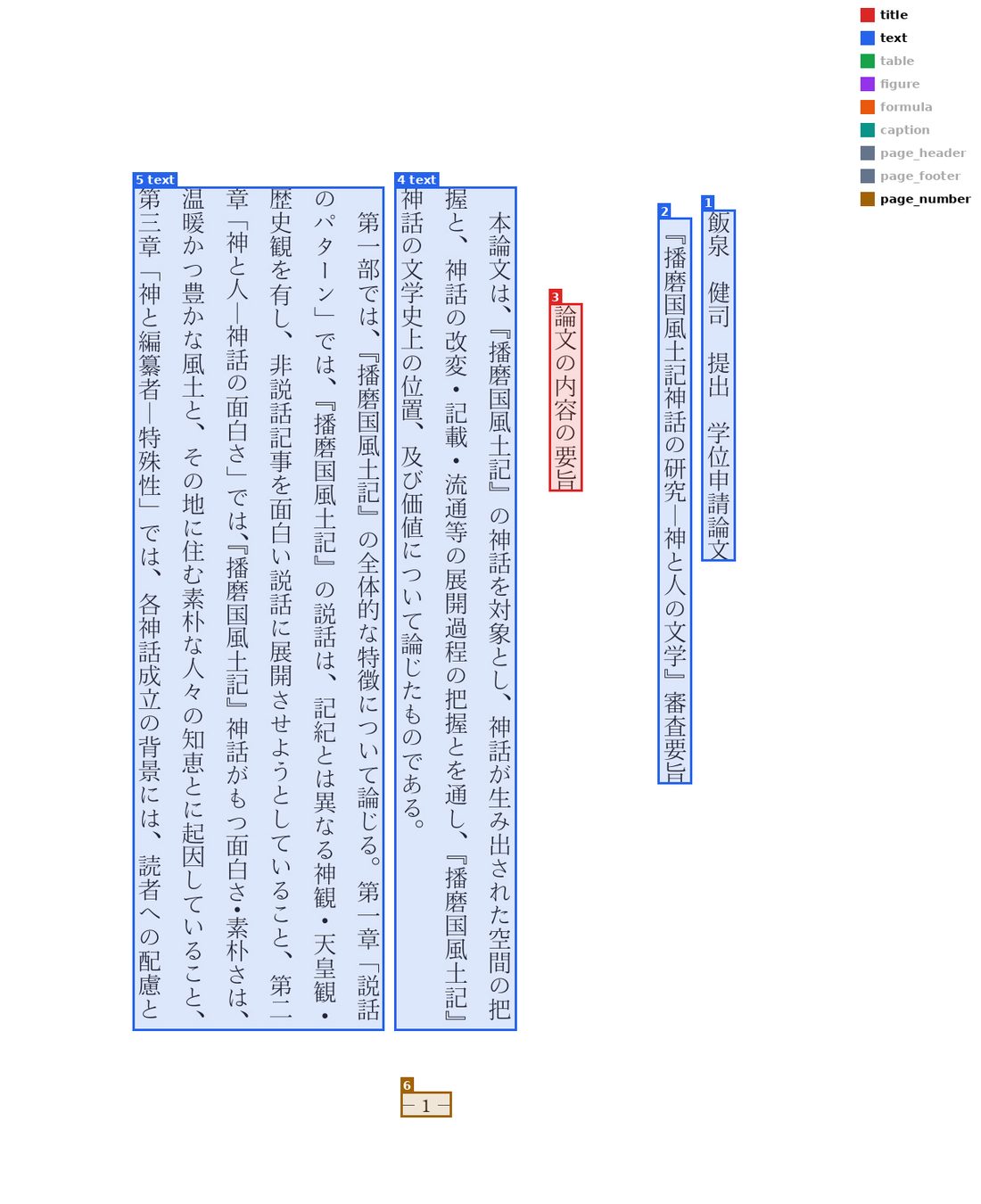}
\caption{bbox / class visualization}
\end{figure}

\begin{Shaded}
\begin{JSONHighlighting}
\{
  \KeyTok{"page"}: [
    \{\KeyTok{"class"}: \StringTok{"text"}, \KeyTok{"bbox"}: [\DecValTok{823}, \DecValTok{174}, \DecValTok{863}, \DecValTok{466}],
     \KeyTok{"contents"}: \StringTok{"飯泉　健司　提出　学位申請論文"}, \KeyTok{"order"}: \DecValTok{1}\},
    \{\KeyTok{"class"}: \StringTok{"text"}, \KeyTok{"bbox"}: [\DecValTok{772}, \DecValTok{181}, \DecValTok{812}, \DecValTok{651}],
     \KeyTok{"contents"}: \StringTok{"『播磨国風土記神話の研究―神と人の文学』審査要旨"}, \KeyTok{"order"}: \DecValTok{2}\},
    \{\KeyTok{"class"}: \StringTok{"title"}, \KeyTok{"bbox"}: [\DecValTok{644}, \DecValTok{252}, \DecValTok{683}, \DecValTok{408}],
     \KeyTok{"contents"}: \StringTok{"論文の内容の要旨"}, \KeyTok{"order"}: \DecValTok{3}\},
    \{\KeyTok{"class"}: \StringTok{"text"}, \KeyTok{"bbox"}: [\DecValTok{463}, \DecValTok{155}, \DecValTok{606}, \DecValTok{856}],
     \KeyTok{"contents"}: \StringTok{"本論文は、『播磨国風土記』の神話を対象とし、神話が生み出された空間の把握と、神話の改変・記載・流通等の展開過程の把握とを通し、『播磨国風土記』神話の文学史上の位置、及び価値について論じたものである。"}, \KeyTok{"order"}: \DecValTok{4}\},
    \{\KeyTok{"class"}: \StringTok{"text"}, \KeyTok{"bbox"}: [\DecValTok{156}, \DecValTok{155}, \DecValTok{451}, \DecValTok{856}],
     \KeyTok{"contents"}: \StringTok{"第一部では、『播磨国風土記』の全体的な特徴について論じる。第一章「説話のパターン」では、『播磨国風土記』の説話は、記紀とは異なる神観・天皇観・歴史観を有し、非説話記事を面白い説話に展開させようとしていること、第二章「神と人―神話の面白さ」では、『播磨国風土記』神話がもつ面白さ･素朴さは、温暖かつ豊かな風土と、その地に住む素朴な人々の知恵とに起因していること、第三章「神と編纂者―特殊性」では、各神話成立の背景には、読者への配慮と"}, \KeyTok{"order"}: \DecValTok{5}\},
    \{\KeyTok{"class"}: \StringTok{"page_number"}, \KeyTok{"bbox"}: [\DecValTok{470}, \DecValTok{907}, \DecValTok{530}, \DecValTok{928}],
     \KeyTok{"contents"}: \StringTok{"－ 1 －"}, \KeyTok{"order"}: \DecValTok{6}\}
  ]
\}
\end{JSONHighlighting}
\end{Shaded}

\medskip\noindent\textbf{C.6\quad JaWildText $\cdot$ Vertical handwriting}\par\nopagebreak

\begin{figure}[H]
\centering
\includegraphics[width=0.95\linewidth]{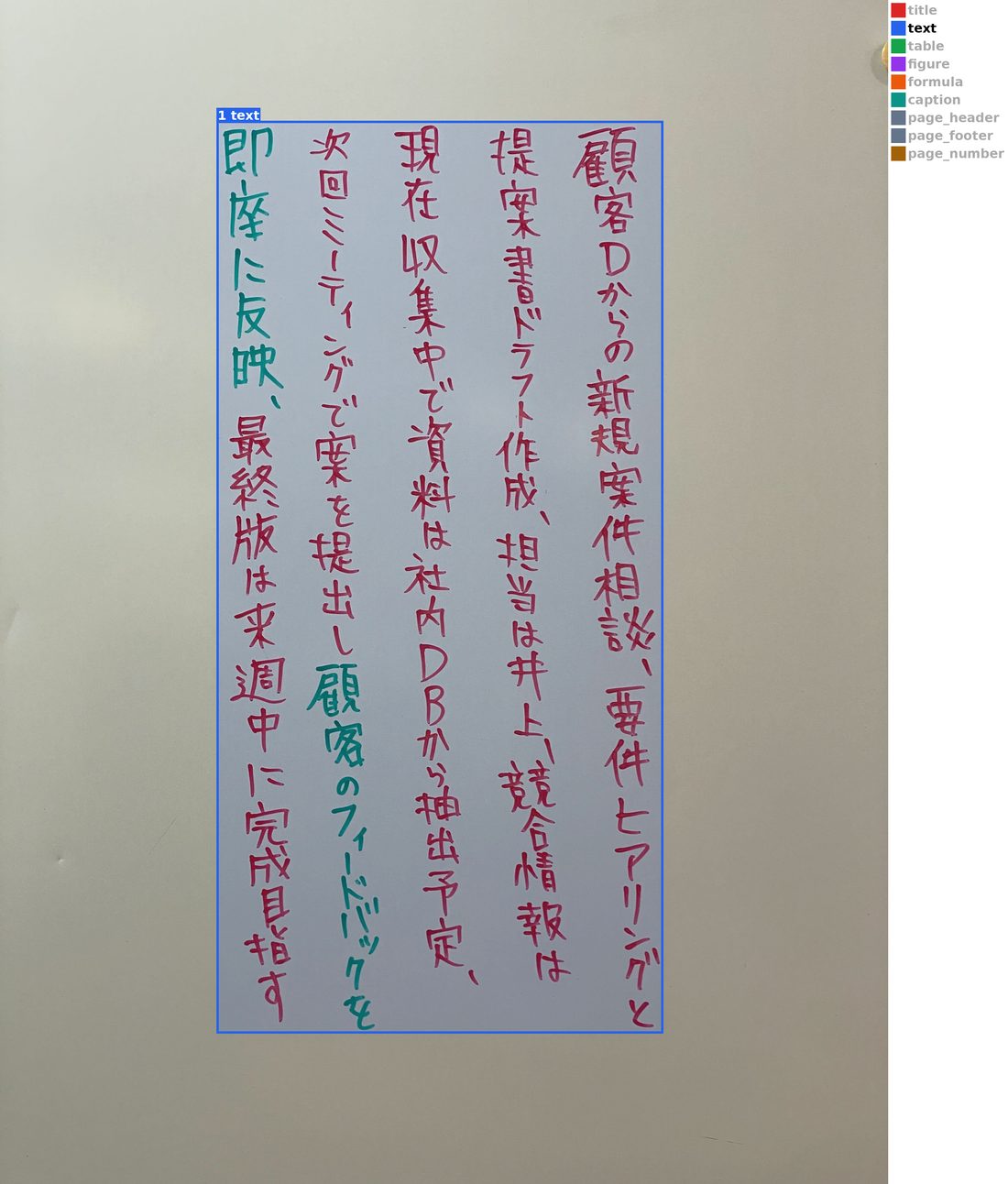}
\caption{bbox / class visualization}
\end{figure}

\begin{Shaded}
\begin{JSONHighlighting}
\{
  \KeyTok{"page"}: [
    \{\KeyTok{"class"}: \StringTok{"text"}, \KeyTok{"bbox"}: [\DecValTok{244}, \DecValTok{102}, \DecValTok{747}, \DecValTok{873}],
     \KeyTok{"contents"}: \StringTok{"顧客Ｄからの新規案件相談、要件ヒアリングと提案書ドラフト作成、担当は井上、競合情報は現在収集中で資料は社内ＤＢから抽出予定、次回ミーティングで案を提出し顧客のフィードバックを即座に反映、最終版は来週中に完成目指す"}, \KeyTok{"order"}: \DecValTok{1}\}
  ]
\}
\end{JSONHighlighting}
\end{Shaded}

\medskip\noindent\textbf{C.7\quad JaWildText $\cdot$ Horizontal handwriting (whiteboard)}\par\nopagebreak

\begin{figure}[H]
\centering
\includegraphics[width=0.95\linewidth]{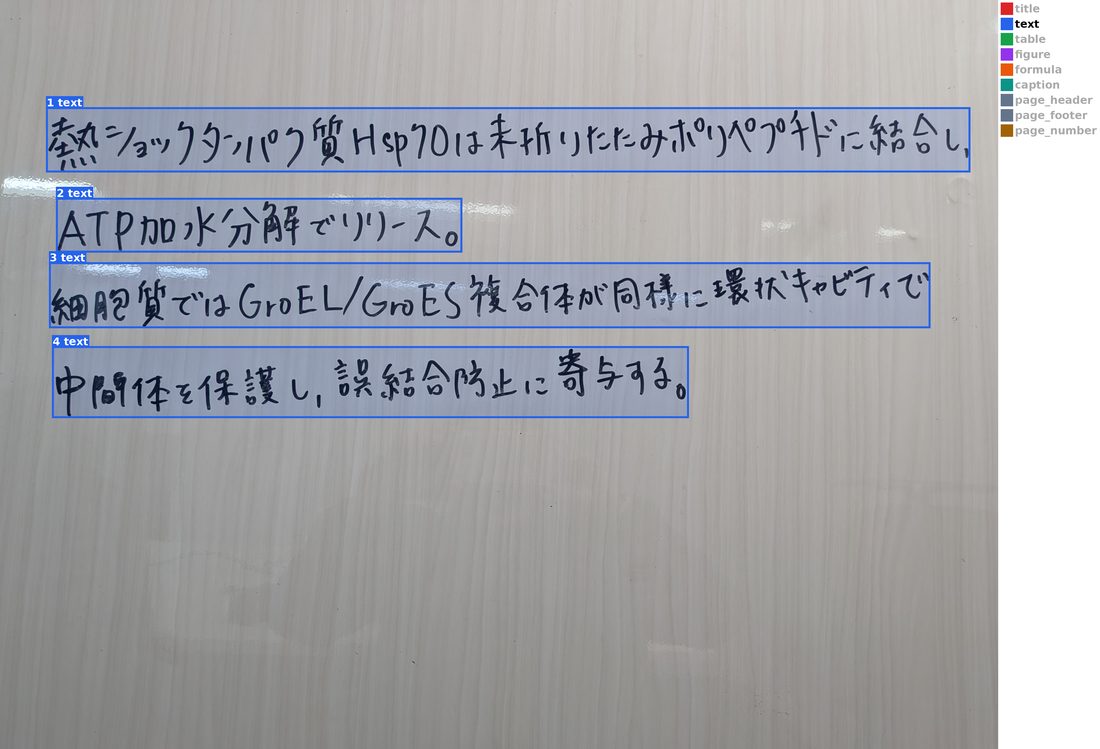}
\caption{bbox / class visualization}
\end{figure}

\begin{Shaded}
\begin{JSONHighlighting}
\{
  \KeyTok{"page"}: [
    \{\KeyTok{"class"}: \StringTok{"text"}, \KeyTok{"bbox"}: [\DecValTok{46}, \DecValTok{143}, \DecValTok{972}, \DecValTok{230}],
     \KeyTok{"contents"}: \StringTok{"熱ショックタンパク質Hsp70は未折りたたみポリペプチドに結合し、"}, \KeyTok{"order"}: \DecValTok{1}\},
    \{\KeyTok{"class"}: \StringTok{"text"}, \KeyTok{"bbox"}: [\DecValTok{56}, \DecValTok{264}, \DecValTok{463}, \DecValTok{337}],
     \KeyTok{"contents"}: \StringTok{"ATP加水分解でリリース。"}, \KeyTok{"order"}: \DecValTok{2}\},
    \{\KeyTok{"class"}: \StringTok{"text"}, \KeyTok{"bbox"}: [\DecValTok{49}, \DecValTok{350}, \DecValTok{932}, \DecValTok{438}],
     \KeyTok{"contents"}: \StringTok{"細胞質ではGroEL/GroES複合体が同様に環状キャビティで"}, \KeyTok{"order"}: \DecValTok{3}\},
    \{\KeyTok{"class"}: \StringTok{"text"}, \KeyTok{"bbox"}: [\DecValTok{52}, \DecValTok{462}, \DecValTok{690}, \DecValTok{558}],
     \KeyTok{"contents"}: \StringTok{"中間体を保護し、誤結合防止に寄与する。"}, \KeyTok{"order"}: \DecValTok{4}\}
  ]
\}
\end{JSONHighlighting}
\end{Shaded}

\section{Training Hyperparameters}\label{sec:D}

\begin{table}[H]
\centering
\caption{Hyperparameters of the three stages.}
\fontsize{7}{8.5}\selectfont
\renewcommand{\arraystretch}{1.15}
\begin{tabularx}{\textwidth}{@{}>{\raggedright\arraybackslash}p{2.5cm}>{\raggedright\arraybackslash}X>{\raggedright\arraybackslash}X>{\raggedright\arraybackslash}X@{}}
\toprule
\textbf{Item} & \textbf{Stage 1 $\cdot$ Curriculum SFT} & \textbf{Stage 2 $\cdot$ Verifiable Preference Optimization} & \textbf{Stage 3 $\cdot$ Verifiable Policy Optimization} \\
\midrule
Initialization & Qwen3.5-0.8B-Base & Stage 1 output & Stage 2 output \\
Framework & Megatron-Bridge & NeMo-RL & NeMo-RL \\
Trainable parameters & language model + vision encoder + vision projector & language model + vision encoder + vision projector & language model (vision tower and merger frozen) \\
Loss & cross-entropy + MTP 0.1 & DPO ($\beta$ 0.05) + chosen NLL $\times$ 1.0 & DAPO token-level, clip 0.2 / 0.28, dual-clip 10, KL 0 \\
Optimizer & Adam (distributed optimizer) & AdamW $\beta$ (0.9, 0.98), wd 0 & AdamW $\beta$ (0.9, 0.999), wd 0 \\
Learning rate & 5e-6 $\rightarrow$ 5e-7 cosine, warmup 100 & 5e-7 constant, warmup 10 steps & 1e-6 constant, warmup 10 steps \\
Batch size & global 32 & global 16 & 32 pages $\times$ 8 rollouts = 256 \\
Sequence length & 10,240 & 10,240 & 12,288 (generation $\leq$ 8,192) \\
\bottomrule
\end{tabularx}
\end{table}

\clearpage
\renewcommand{\refname}{References}


\begin{thebibliography}{99}

\bibitem{dpo} R. Rafailov et al. Direct Preference Optimization: Your Language Model is Secretly a Reward Model. NeurIPS 2023.

\bibitem{dapo} Q. Yu et al. DAPO: An Open-Source LLM Reinforcement Learning System at Scale. \href{https://arxiv.org/abs/2503.14476}{arXiv:2503.14476}, 2025.

\bibitem{qwen38} Qwen Team. Qwen3.8 model release (Qwen3.8-27B, Qwen3.8-Flash-Next). \href{https://huggingface.co/Qwen}{huggingface.co/Qwen}; Qwen Team. On the Design of Qwen3.8-Next Architecture: Evaluation, Efficiency, and Training Stability. arXiv:2608.30320, 2026.

\bibitem{gemma} Gemma Team, Google DeepMind. Gemma 4 Technical Report. \href{https://arxiv.org/abs/2607.02770}{arXiv:2607.02770}, 2026.

\bibitem{nemo} NVIDIA. Nemotron 3 Nano Omni: Efficient and Open Multimodal Intelligence. \href{https://arxiv.org/abs/2604.24954}{arXiv:2604.24954}, 2026.

\bibitem{mistral} Mistral AI. Mistral OCR 4.1 release notes. \href{https://docs.mistral.ai/resources/release-notes/2026-07-16-ocr-4-1-release}{docs.mistral.ai/resources/release-notes/2026-07-16-ocr-4-1-release}, 2026-07-16.

\bibitem{dsocr2} H. Wei, Y. Sun, Y. Li. DeepSeek-OCR 2: Visual Causal Flow. \href{https://arxiv.org/abs/2601.20552}{arXiv:2601.20552}, 2026. \href{https://huggingface.co/deepseek-ai/DeepSeek-OCR-2}{huggingface.co/deepseek-ai/DeepSeek-OCR-2}

\bibitem{glm} S. Duan et al. GLM-OCR Technical Report. \href{https://arxiv.org/abs/2603.10910}{arXiv:2603.10910}, 2026. \href{https://huggingface.co/zai-org/GLM-OCR}{huggingface.co/zai-org/GLM-OCR}

\bibitem{mineru} B. Wang, T. He, L. Ouyang, et al. MinerU2.5-Pro: Pushing the Limits of Data-Centric Document Parsing at Scale. \href{https://arxiv.org/abs/2604.04771}{arXiv:2604.04771}, 2026.

\bibitem{paddle} Z. Zhang, H. Liu, S. Liang, et al. PaddleOCR-VL-1.6: Expanding the Frontier of Document Parsing. \href{https://arxiv.org/abs/2606.03264}{arXiv:2606.03264}, 2026.

\bibitem{xiaomi} X. Chen, A. Du, F. Feng, et al. Xiaomi-OCR-0 Technical Report. \href{https://arxiv.org/abs/2609.36136}{arXiv:2609.36136}, 2026.

\bibitem{teleocr} P. Cai, Z. Zou, S. Liu, et al. TeleOCR: Navigating Document Parsing Across Digital and Camera-Captured Documents. \href{https://arxiv.org/abs/2608.12898v3}{arXiv:2608.12898}, 2026. \href{https://huggingface.co/StarDoc-AI/TeleOCR}{huggingface.co/StarDoc-AI/TeleOCR}

\bibitem{infinity2} Z. Huang, J. Huang, K. Ren, et al. Infinity-Parser2 Technical Report. \href{https://arxiv.org/abs/2607.07836}{arXiv:2607.07836}, 2026. \href{https://huggingface.co/infly/Infinity-Parser2-Pro}{huggingface.co/infly/Infinity-Parser2-Pro}

\bibitem{yomi} K. Kinoshita. YomiToku: Japanese document image analysis engine. \href{https://github.com/kotaro-kinoshita/yomitoku}{github.com/kotaro-kinoshita/yomitoku}.

\bibitem{sara} SB Intuitions. sarashina2.2-ocr. \href{https://huggingface.co/sbintuitions/sarashina2.2-ocr}{huggingface.co/sbintuitions/sarashina2.2-ocr}.

\bibitem{jdr} S. Chen, H. Aida, M. Morinaga, S. Tanaka, K. Arima. Stockmark-Nemotron-3-Nano-Omni-JapanDocReader: Structured Document Parsing via Capability Injection and Forgetting Control. \href{https://arxiv.org/abs/2608.06758}{arXiv:2608.06758}, 2026.

\bibitem{personas} NVIDIA. Nemotron-Personas-Japan. \href{https://huggingface.co/datasets/nvidia/Nemotron-Personas-Japan}{huggingface.co/datasets/nvidia/Nemotron-Personas-Japan}, 2025.

\bibitem{xycut} G. Nagy, S. Seth. Hierarchical Representation of Optically Scanned Documents. In Proc. 7th International Conference on Pattern Recognition (ICPR), 1984.

\bibitem{qwen35} Qwen Team. Qwen3.5-0.8B model card. \href{https://huggingface.co/Qwen/Qwen3.5-0.8B}{huggingface.co/Qwen/Qwen3.5-0.8B}, 2026.

\bibitem{curriculum} Y. Bengio, J. Louradour, R. Collobert, and J. Weston. Curriculum Learning. ICML 2009.

\bibitem{tajwar} F. Tajwar et al. Preference Fine-Tuning of LLMs Should Leverage Suboptimal, On-Policy Data. ICML 2024.

\bibitem{jasyn} Stockmark. OmniDocBench-JASyn. \href{https://huggingface.co/datasets/stockmark/OmniDocBench-JASyn}{huggingface.co/datasets/stockmark/OmniDocBench-JASyn}.

\bibitem{omni} L. Ouyang et al. OmniDocBench: Benchmarking Diverse PDF Document Parsing with Comprehensive Annotations. CVPR 2025.

\bibitem{vjroda} K. Sasagawa, S. Kurita, D. Kawahara. Evaluating Multimodal Large Language Models on Vertically Written Japanese Text. \href{https://arxiv.org/abs/2511.15059}{arXiv:2511.15059}, 2025.

\bibitem{jwt} K. Maeda, N. Okazaki. JaWildText: A Benchmark for Vision-Language Models on Japanese Scene Text Understanding. \href{https://arxiv.org/abs/2603.27942}{arXiv:2603.27942}, 2026.

\bibitem{evalmm} LLM-jp. llm-jp-eval-mm. \href{https://github.com/llm-jp/llm-jp-eval-mm}{github.com/llm-jp/llm-jp-eval-mm}.

\end{thebibliography}
\end{document}